%% file: main.tex
\RequirePackage{fix-cm}
\documentclass[10pt,twocolumn,letterpaper]{article}
\usepackage[pagenumbers]{cvpr}
\input{preamble}
\title{OrthoSLAM: Aerial Localization and Mapping without a Surface Model}
\author{Oussema Dhaouadi$^{1,2}$\thanks{equal contribution}
  \quad Dominik Muhle$^{1,2}$\footnotemark[1] \quad
  Nick Alexander H\"ubner$^{1}$ \\
  Markus Gross$^{1,2}$ \quad Daniel Cremers$^{1,2}$ \\[0.4em]
  {\small $^{1}$Technical University of Munich \quad
  $^{2}$Munich Center for Machine Learning}}
\hypersetup{
  pdftitle={OrthoSLAM: Aerial Localization and Mapping without a Surface Model},
  pdfauthor={Oussema Dhaouadi, Dominik Muhle, Nick Alexander H\"ubner, Markus Gross, Daniel Cremers}
}
\begin{document}
\raggedbottom
\maketitle
\suppressfloats[t]
\input{sections/00_abstract}
\input{sections/00_teaser}
\input{sections/01_introduction}
\input{sections/02_related}
\input{sections/03_orthoba}
\input{sections/04_orthoslam}
\input{sections/05_experiments}
\input{sections/06_conclusion}
\FloatBarrier
\section*{LLM Usage Statement}
The authors developed the research ideas. ChatGPT helped improve the manuscript's clarity and conciseness. Claude assisted in developing the code through iterative reviews, while Codex helped generate the experiments with assistance. The authors designed the figures and used coding assistance to produce them. The authors reviewed all AI-assisted work and take full responsibility for the paper and its findings.
{\small\bibliographystyle{ieeenat_fullname}\bibliography{references}}
\clearpage
\input{supplement/content}
\end{document}

%% file: preamble.tex
\usepackage[T1]{fontenc}
\usepackage{times}
\usepackage{graphicx}
\usepackage{amsmath,amssymb}
\usepackage{booktabs}
\usepackage{placeins}
\usepackage{etoolbox}
\usepackage{colortbl}
\usepackage{tikz}
\usepackage{needspace}
\usepackage{stfloats}
\usepackage{tabularx}
\usepackage{xurl}
\DeclareMathSizes{7.5}{7}{5.25}{5}

\AtEndEnvironment{figure}{\par\vspace{-6pt}}
\AtEndEnvironment{figure*}{\par\vspace{-6pt}}
\AtEndEnvironment{table}{\par\vspace{-6pt}}
\AtEndEnvironment{table*}{\par\vspace{-6pt}}
\makeatletter
\let\ftype@table\ftype@figure
\makeatother

\definecolor{bestcell}{RGB}{205,227,255}
\definecolor{secondcell}{RGB}{233,243,255}
\definecolor{thirdcell}{RGB}{245,249,255}
\definecolor{tableHeader}{HTML}{F2F2F2}
\definecolor{figureMuted}{HTML}{66717A}
\definecolor{worsecell}{HTML}{F3B0B4}
\definecolor{bettercell}{HTML}{A8DFC0}
\definecolor{cvprblue}{HTML}{4169B4}

\usepackage[breaklinks,colorlinks,allcolors=cvprblue]{hyperref}
\usepackage[capitalize]{cleveref}
\crefname{figure}{Fig.}{Figs.}
\Crefname{figure}{Figure}{Figures}
\crefname{table}{Tab.}{Tabs.}
\Crefname{table}{Table}{Tables}
\crefname{section}{Sec.}{Secs.}
\Crefname{section}{Section}{Sections}
\crefname{equation}{Eq.}{Eqs.}
\Crefname{equation}{Equation}{Equations}

\newcommand{\R}{\mathbb{R}}
\newcommand{\e}{\mathbf{e}}
\newcommand{\trans}{\mathsf{T}}
\newcommand{\norm}[1]{\left\lVert#1\right\rVert}
\newcommand{\method}{\mbox{OrthoBA}\xspace}
\newcommand{\slammethod}{\mbox{OrthoSLAM}\xspace}

\DeclareRobustCommand{\seq}[1]{\mbox{\textit{#1}}}
\DeclareRobustCommand{\seqtable}[1]{{\let\sequnderscore\_\def\_{\sequnderscore\allowbreak{}}\textit{#1}}}

%% file: sections/00_abstract.tex
\begin{abstract}
Accurate six-degree-of-freedom localization is essential for unmanned aerial vehicle navigation when satellite positioning is unreliable.
Prior work has addressed this problem by matching live images against geographically referenced orthophotos. Co-registered digital surface models (DSMs) provide height-aligned 3D anchor positions that enable perspective-n-point camera localization. Misaligned, coarse, inaccurate, or out-of-date DSM data can corrupt this camera localization. 
We propose \method, a sliding-window bundle adjustment estimator that jointly estimates georeferenced camera poses and landmark heights without a DSM. We examine weak tilt constraints on flat ground and show how inertial and relative altitude measurements can constrain both orientation and vertical drift.
We then build \slammethod on top of this back end and sensor constraints to enable online localization and sparse mapping, using the orthophoto as the sole reference map.
With an approximate initial pose, the system achieves near-meter horizontal accuracy and higher joint pose recall than all baselines without a DSM input across 10 synthetic and 26 real flights.
With \slammethod, we extend aerial localization and sparse mapping to areas without a high-resolution surface model.~\mbox{Code: \urlstyle{same}\url{https://github.com/tum-vision/OrthoSLAM}}
\end{abstract}

%% file: sections/00_teaser.tex
\begin{figure}[t]
\centering
\includegraphics[width=\columnwidth]{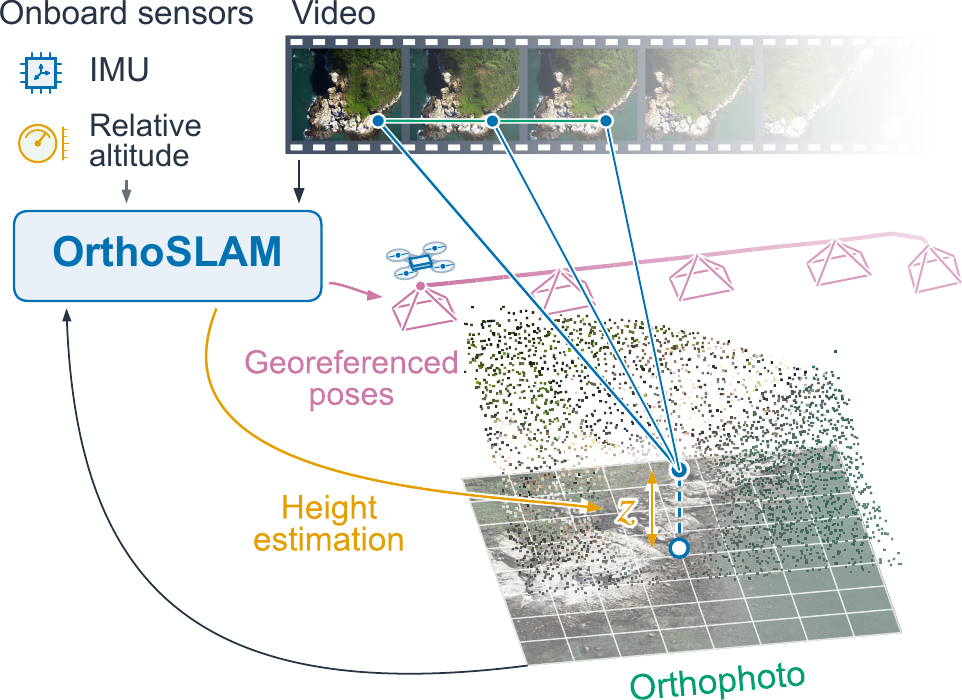}
\caption{\textbf{\slammethod} jointly estimates georeferenced poses and scene heights from UAV video, an orthophoto and onboard sensors, without requiring a surface model.}
\label{fig:geometry}
\end{figure}

%% file: sections/01_introduction.tex
\section{Introduction}
Unmanned aerial vehicles (UAVs) require reliable six-degree-of-freedom (6-DoF) localization for mapping, inspection, and navigation~\cite{colomina2014uas,benjumea2021inspection,bachrach2011range}, with global position typically obtained via a global navigation satellite system (GNSS). When GNSS is unavailable, other sources of localization become necessary. Visual simultaneous localization and mapping (SLAM) is able to provide accurate poses from video(-inertial) data, but only relative to a local coordinate system. To obtain georeferenced poses, matching image data to known georeferenced digital orthophotos (DOPs) has become popular~\cite{ortholoc,orthotrack,anyvisloc}. However, orthophotos do not provide the surface height at each pixel.
OrthoLoC~\cite{ortholoc} and AnyVisLoc~\cite{anyvisloc} use a digital surface model (DSM) to lift matched DOP points to georeferenced 3D coordinates. OrthoTrack~\cite{orthotrack} then propagates matched anchor keypoints across a video to localize the UAV pose.
This requires a co-registered surface model with sufficient detail and proper alignment with the orthophoto.

We build on work that aligns UAV trajectories using orthophotos alone. Prior work integrates map matches with known XY coordinates through visual-inertial odometry (VIO) \cite{mao2022}, structure-from-motion (SfM) alignment \cite{larsson2021}, Kalman filters \cite{ngps}, or offline map-constrained bundle adjustment (BA) \cite{kume2015}. In this work, we tightly integrate orthophoto matches into the online reconstruction to constrain shared scene points, supporting georeferenced pose estimation and 3D reconstruction.

An orthophoto match places a feature on a vertical line at known horizontal coordinates (see \cref{fig:geometry}).
Multiple images viewing that landmark must all agree on a single height along the line.
The map anchors it in the horizontal plane, while motion provides the information needed to complete the third dimension.
We present \method, an online sliding-window BA formulation that jointly estimates georeferenced camera poses and shared landmark heights as UAV frames arrive.
It anchors the growing reconstruction to the DOP without a precomputed scene model.

However, over near-flat terrain, camera tilt and horizontal position are very poorly separated.
We explain how terrain relief and inertial measurements help constrain tilt.
Relative-altitude measurements constrain vertical drift and, with sufficient horizontal motion, also constrain tilt.

We then build \slammethod\ with \method\ as its optimization back end and a front end for feature tracking, keyframe selection, and map matching.
Its inputs are calibrated monocular video, a georeferenced orthophoto, inertial measurement unit (IMU) readings, and relative-altitude cues, such as barometer readings.
For flights without a known starting pose, we use an image retrieval initializer to find and validate candidate map regions.

We evaluate \slammethod\ on 36 flights from rendered MovingDrone~\cite{orthotrack} and real UAVScenes~\cite{uavscenes2025,marslvig2024}, MultiFly~\cite{multifly2026} (all with different sensor inputs).
With an approximate initial pose and inertial and relative altitude measurements, OrthoSLAM achieves near-meter horizontal accuracy on all three datasets.
It also achieves higher pose recall than the baselines without a surface model on all the datasets.
We evaluate height recovery from shared landmarks and quantify the effects of inertial and relative-altitude measurements through sensor ablations.
When a DSM is available, the same system can use the elevation data to further improve accuracy.

In summary, our contributions are:
\begin{itemize}
\setlength{\itemsep}{1pt}\setlength{\parskip}{0pt}
\item We propose \method, a sliding-window BA back end that jointly refines UAV poses and shared landmark heights using DOP matches (no DSM required).
\item We analyze weak tilt constraints on flat ground and show how inertial and relative-altitude measurements constrain tilt and vertical drift.
\item We build \slammethod\ on this back end and assess localization, height recovery, and map- and sensor-dependence across three datasets. Among the evaluated methods, we achieve the highest pose recall in DSM-free localization.
\end{itemize}

%% file: sections/02_related.tex
\section{Related Work}
\label{sec:related}
We summarize in \cref{tab:taxonomy} how orthophoto matches constrain the reconstructed geometry and camera motion.
\paragraph{Reconstruction alignment and pose fusion.}
SfM and visual-inertial odometry recover camera motion and scene structure in a local frame~\cite{schoenberger2016sfm,vins}.
Orthophoto matches can then place that estimate in geographic coordinates.
For a complete reconstruction, Larsson et al.~\cite{larsson2021} model the cameras as a single general camera and align it to an orthophoto via a similarity transform.
During flight, Kinnari et al.~\cite{kinnari2021} correct odometry via map matches using a particle filter and rectify the images with a plane fitted to local landmarks.
Mao et al.~\cite{mao2022} register the points reconstructed by VINS-Mono~\cite{vins} to a georeferenced 2D map and fuse the resulting poses in a pose graph.
NGPS~\cite{ngps} fuses satellite-map matches with VIO and IMU data via an unscented Kalman filter (UKF) and pose graph optimization (PGO).
It builds a georeferenced image map by projecting the UAV frames onto an altitude-defined ground plane (optionally using terrain data).
These approaches reconstruct or update the poses, but constraining scene points during reconstruction also requires accounting for unknown heights.
\begin{table}[t]
\centering\footnotesize\setlength{\tabcolsep}{1pt}
\renewcommand{\arraystretch}{1.1}
\caption{\textbf{Localization and mapping using orthophotos.} OrthoSLAM is a method that combines joint map-constrained bundle adjustment with online reconstruction and requires neither a DSM nor pre-computed SfM points.}
\label{tab:taxonomy}
\begin{tabular*}{\columnwidth}{@{\extracolsep{\fill}}lllccc@{}}
\toprule
Approach & Venue & \shortstack[l]{Supplied\\geometry} & \shortstack{Georef.\\method} & \shortstack{Joint\\BA} & Online \\
\midrule
\rowcolor{tableHeader}\multicolumn{6}{l}{\raisebox{-0.12em}{\includegraphics[height=.95em]{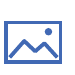}}\ \textit{Single image}} \\
Sekii et al.~\cite{sekii2013} & TCVA'13 & -- & Vertical lines & $\times$ & $\times$ \\
Larsson et al.~\cite{larsson2021} & ICCV'21 & -- & OP epipolar & $\times$ & $\times$ \\
OrthoLoC~\cite{ortholoc} & NeurIPS'25 & DSM & PnP & $\times$ & $\times$ \\
Li et al.~\cite{li2026ah} & Meas.'26 & -- & AH-epipolar & $\times$ & $\times$ \\
AnyVisLoc~\cite{anyvisloc} & CVPR-F'26 & DSM & PnP & $\times$ & $\times$ \\
Ye et al.~\cite{ye2026} & arXiv'26 & -- & LDVP & $\times$ & $\times$ \\
\addlinespace[2pt]
\rowcolor{tableHeader}\multicolumn{6}{l}{\raisebox{-0.12em}{\includegraphics[height=.95em]{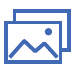}}\ \textit{Image collection}} \\
Zhuo et al.~\cite{zhuo2017} & RS'17 & DSM & XYZ BA & $\checkmark$ & $\times$ \\
\addlinespace[2pt]
\rowcolor{tableHeader}\multicolumn{6}{l}{\raisebox{-0.12em}{\includegraphics[height=.95em]{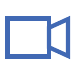}}\ \textit{Video}} \\
Kume et al.~\cite{kume2015} & CVIU'15 & SfM points & XY BA & $\checkmark$ & $\times$ \\
Kinnari et al.~\cite{kinnari2021} & ICAR'21 & VIO points & Particle filter & $\times$ & $\checkmark$ \\
Mao et al.~\cite{mao2022} & IROS'22 & VIO points & Pose graph & $\times$ & $\checkmark$ \\
OrthoTrack~\cite{orthotrack} & ECCV'26 & DSM & PnP + flow & $\times$ & $\checkmark$ \\
NGPS~\cite{ngps} & IROS'26 & Terrain (opt.) & UKF + PGO & $\times$ & $\checkmark$ \\
\textbf{\slammethod} & -- & -- & \textbf{\method} & $\checkmark$ & $\checkmark$ \\
\bottomrule
\end{tabular*}
\vspace{-6pt}
\end{table}
\paragraph{Localization with a DSM.}
A DSM provides these heights directly, turning the orthophoto matches into 3D anchors.
OrthoLoC~\cite{ortholoc} and AnyVisLoc~\cite{anyvisloc} then estimate camera pose from these anchors via perspective-n-point (PnP).
OrthoTrack~\cite{orthotrack} carries the anchors through the video via optical flow.
To constrain a reconstruction, Zhuo et al.~\cite{zhuo2017} use a georeferenced aerial or satellite reference to anchor the offline BA over the UAV image blocks.
These methods therefore require scene heights that are aligned with the reference imagery.
\paragraph{Localization without a DSM.}
When such heights are unavailable, an orthophoto match still fixes the point's easting and northing and places it on a vertical line.
Orthographic-perspective (OP) geometry describes the relationship between this map observation and a perspective image ray~\cite{larsson2021}.
Sekii et al.~\cite{sekii2013} use vertical lines for single-image pose and then recover relative point heights.
Larsson et al.~\cite{larsson2021} remove depth in this geometry to arrive at pose solvers, one of which has a known vertical.
This single image approach requires neither a DSM nor a pre-computed reconstruction.
Li et al.~\cite{li2026ah} estimate UAV pose using antisymmetric-homography (AH) epipolar geometry.
Ye et al.~\cite{ye2026} eliminate unknown point depths via latent depth variable projection (LDVP) and examine weak tilt constraints over very flat terrain.
For multiple views, Kume et al.~\cite{kume2015} refine poses and shared 3D points in offline bundle adjustment using aerial image XY constraints.
Their pipeline starts with SfM and uses approximate positions and gravity to obtain map matches.
We instead constrain the growing reconstruction within a sliding window as UAV frames come in, with no pre-computed SfM. We use inertial and relative altitude measurements to further constrain pose and relative height. These onboard sensors are typically available on each UAV.

%% file: sections/03_orthoba.tex
\section{\method}
\label{sec:method}

\method\ jointly refines camera poses and shared landmark heights without a DSM.
As the optimization back end, it fuses the orthophoto, image, and sensor constraints within a sliding window of selected video frames (keyframes).

\subsection{Map constraints and shared landmarks}
An exact image-to-orthophoto match fixes a landmark's horizontal map coordinates but leaves its height unknown. Observations of a landmark across different images constrain its metric height with respect to the camera poses.

We index $N$ camera views by $i$ and landmarks by $j$, in a metric world frame with vertical axis $\e_3=(0,0,1)^\trans$.
An orthophoto match gives $\mathbf{q}_j=(X_j,Y_j)^\trans=\mathbf{A}\mathbf{P}_j$, where $\mathbf{A}$ selects the horizontal coordinates of landmark $\mathbf{P}_j\in\R^3$.
An exact match places it on a vertical line,
\begin{equation}
 \mathbf{P}_j=\bar{\mathbf{q}}_j+z_j\e_3,\qquad \bar{\mathbf{q}}_j=(X_j,Y_j,0)^\trans,
\label{eq:line}
\end{equation}
where only its height $z_j$ is unknown. View $i$ observes landmark $j$ at pixel $\mathbf{u}_{ij}$.
For camera-to-world rotation $\mathbf{R}_i$, world-frame camera position $\mathbf{C}_i$ and known intrinsic matrix $\mathbf{K}_i$, the predicted pixel location is
\begin{equation}
 \hat{\mathbf{u}}_{ij}=\pi\!\left(\mathbf{K}_i\mathbf{R}_i^\trans(\mathbf{P}_j-\mathbf{C}_i)\right),
\label{eq:persp}
\end{equation}
where $\pi((x,y,z)^\trans) = (x/z,y/z)^\trans$ performs the perspective division.
Sharing $z_j$ across views couples height and pose through a single 3D point.

To account for map and matching errors, we allow a horizontal correction $\boldsymbol{\delta}_j\in\R^2$, shared across views:
\begin{equation}
 \mathbf{P}_j=\begin{bmatrix}\mathbf{q}_j+\boldsymbol{\delta}_j\\z_j\end{bmatrix},
 \qquad
 E_o=\frac12\sum_{j\in\mathcal M}\frac{\|\boldsymbol{\delta}_j\|^2}{\sigma_o^2}.
 \label{eq:map}
\end{equation}
Here $\mathcal M$ indexes the map-matched landmarks and $\sigma_o=1$\,m sets their horizontal uncertainty scale.

\begin{figure}[t]
\centering\includegraphics[width=\columnwidth]{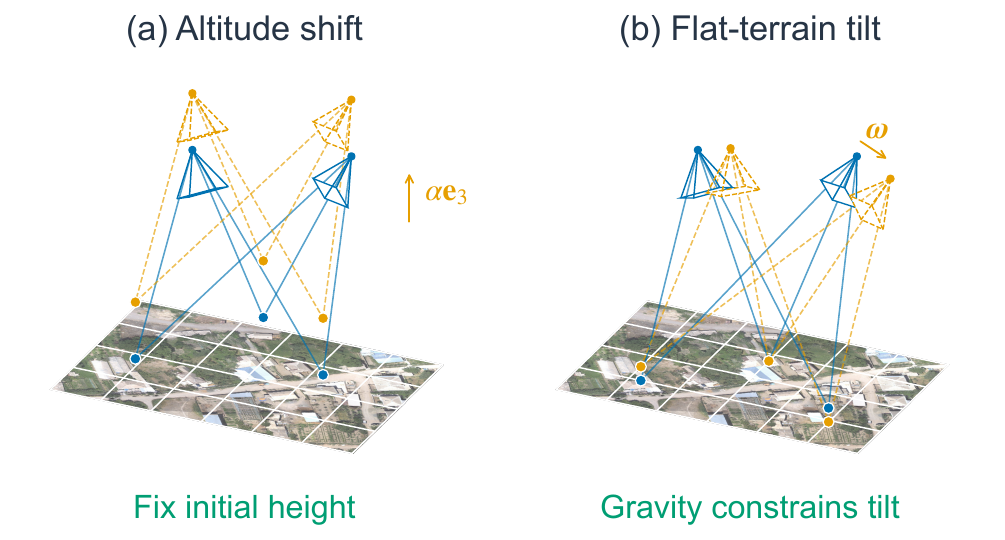}
\caption{\textbf{Height reference and tilt sensitivity.}
\textbf{(a)} A common vertical shift preserves image and map projections.
\textbf{(b)} Over flat terrain, coordinated changes in camera poses and landmark heights preserve them to first order under tilt.
Blue and dashed orange show the original and perturbed configurations.}
\label{fig:ambiguities}
\end{figure}

\begin{figure*}[t]
\centering
\captionsetup{skip=9pt}
\includegraphics[width=\textwidth]{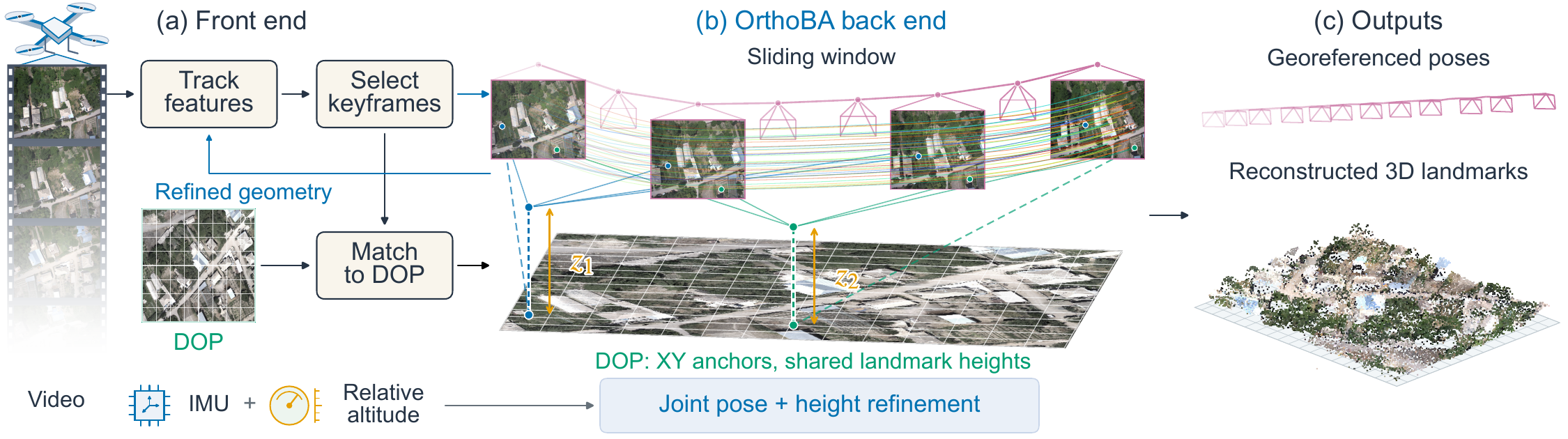}
\caption{\textbf{OrthoSLAM pipeline.}
\textbf{(a)} We track features and match keyframes to the orthophoto.
\textbf{(b)} OrthoBA jointly refines poses and heights from map matches and onboard sensors.
\textbf{(c)} OrthoSLAM outputs georeferenced camera poses and sparse landmark heights.}
\label{fig:orthoslam-pipeline}
\end{figure*}

\subsection{Height reference and tilt sensitivity}
\label{sec:geometry}

\paragraph{Height reference.}
Without a global reference height, the solution retains a vertical translation ambiguity (\cref{fig:ambiguities}a).
We use the first camera as our height origin. Its geographic elevation is needed only to convert relative heights to geographic elevations.
Height above ground level (AGL) instead measures camera height relative to the local ground and is unchanged by this offset.
Shifting every $\mathbf{C}_i$ and $\mathbf{P}_j$ by $\alpha\e_3$ leaves both projections unchanged~\cite{larsson2021}, since $\mathbf{P}_j-\mathbf{C}_i$ is unchanged and $\mathbf{A}\e_3=\mathbf{0}$.

\paragraph{Tilt on flat terrain.}
We consider landmarks on a horizontal plane $z=0$.
Tilting the cameras and landmarks together maintains their relative viewing geometry.
For a small tilt, the landmarks only move vertically to first order, so their fixed map coordinates cannot detect that change (\cref{fig:ambiguities}b).
For a small rotation $\boldsymbol{\omega}=(\omega_x,\omega_y,0)^\trans$ about the horizontal axes, the corresponding first-order changes are
\begin{equation}
 \begin{split}
 \Delta \mathbf{R}_i&=[\boldsymbol{\omega}]_\times \mathbf{R}_i,\qquad \Delta \mathbf{C}_i=\boldsymbol{\omega}\times \mathbf{C}_i,\\
 \Delta z_j&=\omega_xY_j-\omega_yX_j.
 \end{split}
\label{eq:flatnull}
\end{equation}
Here $\Delta$ denotes a first-order increment and $[\boldsymbol{\omega}]_\times$ the matrix satisfying $[\boldsymbol{\omega}]_\times \mathbf{v}=\boldsymbol{\omega}\times \mathbf{v}$ for any $\mathbf{v}\in\R^3$.
The effect on the predicted measurements is only at second order, so small tilts are not easily detectable.
The supplement proves this first-order invariance.
At camera height $H$ above the plane, a shared tilt error of $\delta\theta$ radians can result in a horizontal error of scale $H|\delta\theta|$.
Fixing the height origin does not solve these weak tilt constraints.

With terrain relief (i.e., height variation), the same tilt will move landmarks at different heights by different horizontal amounts.
A common translation cannot eliminate all of these shifts, so DOP matches become sensitive to tilt.
This sensitivity depends on landmark heights and distribution, as well as camera motion and noise.
This links the single-view coupling between tilt and translation~\cite{ye2026} to shared reconstruction and motivates sensor constraints over flat terrain.

\subsection{Inertial and relative-altitude constraints}
\label{sec:sensors}
Inertial and relative-altitude measurements provide complementary constraints on the coupled tilt and height ambiguity.

\paragraph{Altitude.}
We write camera $i$'s height as $C_{iz}=\e_3^\trans \mathbf{C}_i$.
An initial Gaussian prior on $C_{1z}$, with mean $z_{\rm ref}=0$ and standard deviation $0.1$\,cm, fixes the height origin and is carried by the marginalization prior.
We constrain the vertical drift via the altitude changes $\tilde a_i$ relative to the first reading, which can be obtained from an onboard barometer.
With assumed standard deviation $\sigma_a$ in meters, their cost is
\begin{equation}
 E_a=\frac12\sum_{i=1}^{N}\frac{(C_{iz}-z_{\rm ref}-\tilde a_i)^2}{\sigma_a^2}.
\label{eq:relative-altitude}
\end{equation}
Tilting an estimated trajectory will change its vertical displacements as the camera moves horizontally.
Relative-altitude measurements therefore also constrain tilt.
For displacement $\mathbf{d}_i=\mathbf{C}_i-\mathbf{C}_1$, with horizontal components $d_{ix}$ and $d_{iy}$, \cref{eq:flatnull} gives
\begin{equation}
 \Delta(C_{iz}-C_{1z})=d_{iy}\omega_x-d_{ix}\omega_y.
\label{eq:altitude_tilt}
\end{equation}
Relative altitude provides no tilt constraint in hover.
Straight-line motion constrains one tilt direction, while motion spanning the horizontal plane constrains both.
The supplement provides the derivation and numerical checks.

\paragraph{Tilt.}
Gravity constrains both tilt directions but leaves heading unconstrained in visual-inertial odometry~\cite{vins}.
The inertial cost $E_{\rm IMU}$ couples poses, velocities, and sensor biases through covariance-weighted IMU preintegration~\cite{forster2017} and bias random-walk penalties.
A shared attitude or camera-IMU calibration error will bias this reference across frames, so more views will not necessarily eliminate the error.

\subsection{Joint estimation}
\label{sec:optimization}
Free landmarks lack map matches. We triangulate and optimize their 3D positions without $E_o$ to support relative motion when map matching fails.
All landmarks use reprojection residuals $\mathbf{r}_{ij}=\hat{\mathbf{u}}_{ij}-\mathbf{u}_{ij}$.

We fit horizontal position and orientation (5 DoF) to keyframe orthophoto matches, with soft inertial tilt guidance when available and a fixed-tilt fallback.
We use the accepted map-based estimates of rotation $\tilde{\mathbf{R}}_i$ and horizontal position $\tilde{\mathbf{c}}_i$ to regularize the joint BA:
\begin{align}
 E_{\rm pose}={}&\frac12\sum_{i\in\mathcal F}\left(
 \frac{\|\operatorname{Log}(\mathbf{R}_i\tilde{\mathbf{R}}_i^\trans)\|^2}{\sigma_{R,i}^2}
 +\frac{\|\mathbf{A}\mathbf{C}_i-\tilde{\mathbf{c}}_i\|^2}{\sigma_{xy,i}^2}\right)\notag\\
 &+\frac12\sum_{i\in\mathcal F_0}\frac{(C_{iz}-\hat C_{iz})^2}{\sigma_{xy,i}^2}.
\label{eq:map-pose}
\end{align}
Here $\mathcal F$ indexes these keyframes, $\mathcal F_0$ those without altitude input, and $\hat C_{iz}$ the height estimate stored at acceptance.
$\operatorname{Log}$ returns a rotation vector, and $\sigma_{R,i}$ and $\sigma_{xy,i}$ weaken regularization at low relief.
The stored-height term uses the same positional regularization scale $\sigma_{xy,i}$.
These estimates reuse map matches and are not independent measurements.

Combining image, map and sensor constraints gives
\begin{equation}
\begin{split}
 E_{\rm BA}=& \frac{1}{2\sigma_{\rm px}^2}\sum_{(i,j)\in\mathcal O}\rho(\norm{\mathbf{r}_{ij}}^2)
       +E_o+E_{\rm IMU} \\
       & +E_a+E_{\rm pose}+E_{\rm marg}.
\end{split}
\label{eq:objective}
\end{equation}
Here $\mathcal O$ indexes map-matched and free observations, \mbox{$\sigma_{\rm px}=1$\,pixel}, and $\rho$ is the Huber loss with a 2-pixel transition.
We jointly optimize poses, landmarks, velocities, and IMU biases.

We retain up to eight keyframes and marginalize old states~\cite{basalt,okvis2}.
The quadratic $E_{\rm marg}$ carries this information and initial height, velocity, and bias priors.

A DSM adds \mbox{$E_{\rm DSM}=\frac{1}{2\sigma_{\rm DSM}^2}\sum_{j\in\mathcal M}(z_j-\tilde z_j)^2$}, using heights $\tilde z_j$ in the same height reference. We set \mbox{$\sigma_o=\sigma_{\rm DSM}=0.1$\,cm} to effectively fix the 3D anchors.

%% file: sections/04_orthoslam.tex
\section{OrthoSLAM}
\label{sec:application}
\slammethod\ combines a tracking and map-matching front end with \method\ as its optimization back end.
Tracking, map updates, and recovery anchor the trajectory (\cref{fig:orthoslam-pipeline}).

\paragraph{Initialization.}
By default, we use an approximate pose and AGL to project image rays onto an assumed horizontal ground plane.
Their footprint selects a heading-aligned crop, enlarged for prior uncertainty. The plane imposes no landmark-height constraint.
FlexGlue~\cite{flexglue} matches the first image to this crop. An orthographic fit guided by gravity estimates horizontal position and orientation.
We accept valid fits within 35\,m of the position prior. Heading only orients the crop.
The first camera defines zero height, as in \cref{sec:sensors}.

\begin{figure}[t]
\centering
\includegraphics[width=\columnwidth]{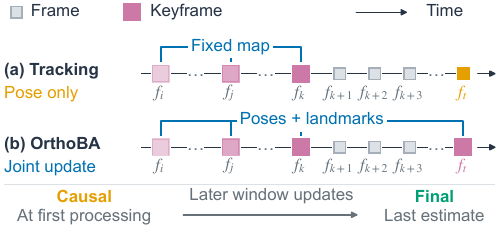}
\caption{\textbf{Pose estimation and evaluation.}
We first estimate the pose of the incoming frame $f_t$ against fixed landmarks (a). If selected as a keyframe, it enters OrthoBA with retained poses and landmarks (b).
Causal scores use the pose reported when each frame is first processed, before refinement from later frames. Final scores use the latest pose after completing local window updates.}
\label{fig:window-operation}
\end{figure}

\paragraph{Tracking and map updates.}
From the first accepted pose and orthophoto matches, we initialize sparse landmarks with heights estimated from image rays.
As new frames arrive, Basalt's image-patch tracker~\cite{basalt} follows map-matched and free landmarks while we refine the current pose with their positions fixed (\cref{fig:window-operation}).

We select a new keyframe when map-associated tracks become scarce or the maximum frame interval is reached.
Its estimated pose and scene height guide the next DOP crop, whose matches add or update horizontal landmark observations.
The single-image fit in \cref{sec:optimization} supplies $E_{\rm pose}$ when accepted.
Keyframes without an accepted fit still contribute tracked-landmark observations and inertial factors.
\method\ then jointly refines all window poses and landmarks, feeding the updated geometry back into tracking.
Intermediate frames retain their relative transforms to a reference keyframe and follow its later pose updates.

If map matching becomes unreliable, we track relative motion using free landmarks and inertial measurements.
We expand the orthophoto search and accept a fix when matches support the pose and estimates agree across frames.

\paragraph{Initialization without a pose prior.}
Without an approximate pose or measured AGL, we use AnyLoc-style retrieval~\cite{keetha2023anyloc} to propose overlapping tiles at preset ground scales and orientations within the supplied DOP extent.
We match candidates with RoMa v2~\cite{roma2} and verify them with robust homography fits, which determine the crop location, orientation and scale.
We then rematch the selected crop and estimate horizontal position and full orientation with an image-only orthographic solver.
The matched map coordinates anchor the same tracking and optimization cycle, with the first camera again defining zero height.
During ambiguous starts, local VIO estimates relative motion and inertial states while we query each new keyframe for initialization.
For delayed starts, FlexGlue~\cite{flexglue} supplies matches. We anchor once map-pose estimates agree across two keyframes.

%% file: sections/05_experiments.tex
\makeatletter\def\ftype@table{2}\makeatother
\section{Experiments}
\label{sec:experiments}
We evaluate localization, height recovery, sensor contributions, map changes, and initialization.
The supplement provides additional details, experiments, qualitative results, and a runtime analysis.

\subsection{Experimental setup}
\label{sec:setup}
\paragraph{Datasets.}
Our 36 flights cover both real and rendered scenes and include near-nadir and oblique views (see \cref{tab:datasets}).
UAVScenes~\cite{uavscenes2025,marslvig2024} mostly comprises nadir video with poses refined using light detection and ranging (LiDAR). We exclude two flights lacking the required sensors.
MovingDrone~\cite{orthotrack} provides rendered (mostly oblique) video with exact poses.
MultiFly~\cite{multifly2026} adds real suburban flights at 30/50\,m with an approximately $45^\circ$ camera tilt and reference poses from real-time kinematic (RTK) GNSS and an inertial navigation system (INS).
UAVScenes maps are derived from its released LiDAR mesh. The other datasets use separately surveyed public maps.

\begin{table}[t]
\centering\footnotesize\setlength{\tabcolsep}{2pt}
\caption{\textbf{Evaluation datasets.} Input frame rates and native DOP/DSM spacing. Flight duration, horizontal path and speed are averaged across flights.}
\label{tab:datasets}
\input{tables/dataset_overview}
\end{table}

\begin{table*}[t]
\centering\fontsize{7.9}{9.1}\selectfont\setlength{\tabcolsep}{.5pt}\renewcommand{\arraystretch}{1.08}
\caption{\textbf{Georeferenced localization results.} XY/ATE (m), SR/R@5/$\mathrm{AUC}_{10}$ (\%). Blue shades: {\setlength{\fboxsep}{1pt}\colorbox{bestcell}{\textbf{best}}, \colorbox{secondcell}{second}, \colorbox{thirdcell}{third}} per metric, dataset and DSM group. Post-hoc alignment georeferences precomputed trajectories or reconstructions. Inertial: IMU or gravity. $^{*}$Fixed initial tilt. $^\dagger$Noisy XYZ positions and gravity. $^\ddagger$Heading measurements.}
\label{tab:pose_dsm_free}
\input{tables/pose_main_grouped}
\end{table*}

\setcounter{topnumber}{1}
\begin{table}[t]
\centering\fontsize{8}{9.3}\selectfont\setlength{\tabcolsep}{0.8pt}
\caption{\textbf{Reconstruction accuracy and coverage.} $e_h$ (m), $C_1$ (\%). Blue shades as in \cref{tab:pose_dsm_free}.}
\label{tab:reconstruction_scene}
\input{tables/main_height}
\vspace{-6pt}
\end{table}

\begin{table}[t]
\centering\fontsize{7.5}{9.1}\selectfont\setlength{\tabcolsep}{1.3pt}
\caption{\textbf{Sensor contributions.} Default: absolute scores. Others: changes (SR/R@5 in percentage points, XY in m). {\setlength{\fboxsep}{1pt}\colorbox{worsecell}{Red}/\colorbox{bettercell}{green}}: worse/better. Darker shades show larger changes from Default within each column.}
\label{tab:fixed_start_main}
\input{tables/main_ablation}
\end{table}

For the sensor constraints in \cref{sec:sensors}, UAVScenes provides the recorded IMU and DJI-fused altitude~\cite{dji_osdk_telemetry}. MultiFly provides a bias-compensated OxTS IMU.
MovingDrone and MultiFly lack barometer recordings, so we simulate altitude from reference motion with Gaussian reading noise ($\sigma=0.5$\,m) and a 0.05\,m/$\sqrt{\rm s}$ bias walk, then subtract the first reading. MovingDrone also uses a simulated IMU.

\paragraph{Implementation.}
We use FlexGlue~\cite{flexglue} for the image-to-orthophoto matches in \cref{sec:application} at 640-pixel resolution.
Basalt~\cite{basalt} tracks patches at half resolution. Additional corners supply free landmarks.
The default crop uses Gaussian prior standard deviations of 10\,m per horizontal axis and $10^\circ$ in heading.
The AGL estimate used to select the map crop is nominally 30/50\,m on MultiFly and reference-derived with 20\,\% relative Gaussian standard deviation elsewhere.
The first crop uses reference tilt. Pose fitting uses recorded acceleration on UAVScenes/MultiFly and reference tilt biased by $0.3^\circ$ on MovingDrone.
Altitude residual scales are 0.3\,m on UAVScenes and 0.5\,m otherwise.

\begin{figure*}[t]
\captionsetup{skip=3pt}
\centering\input{figures/qualitative_results_layout.tex}
\par\vspace{-12pt}
\caption{\textbf{Localization and sparse reconstruction on UAVScenes~\cite{uavscenes2025}.} Trajectories use the results in \cref{tab:pose_dsm_free}, with causal poses for OrthoSLAM. Height errors are computed against reference heights.}
\label{fig:qualitative_localization}
\label{fig:sparse_height_recovery}
\end{figure*}
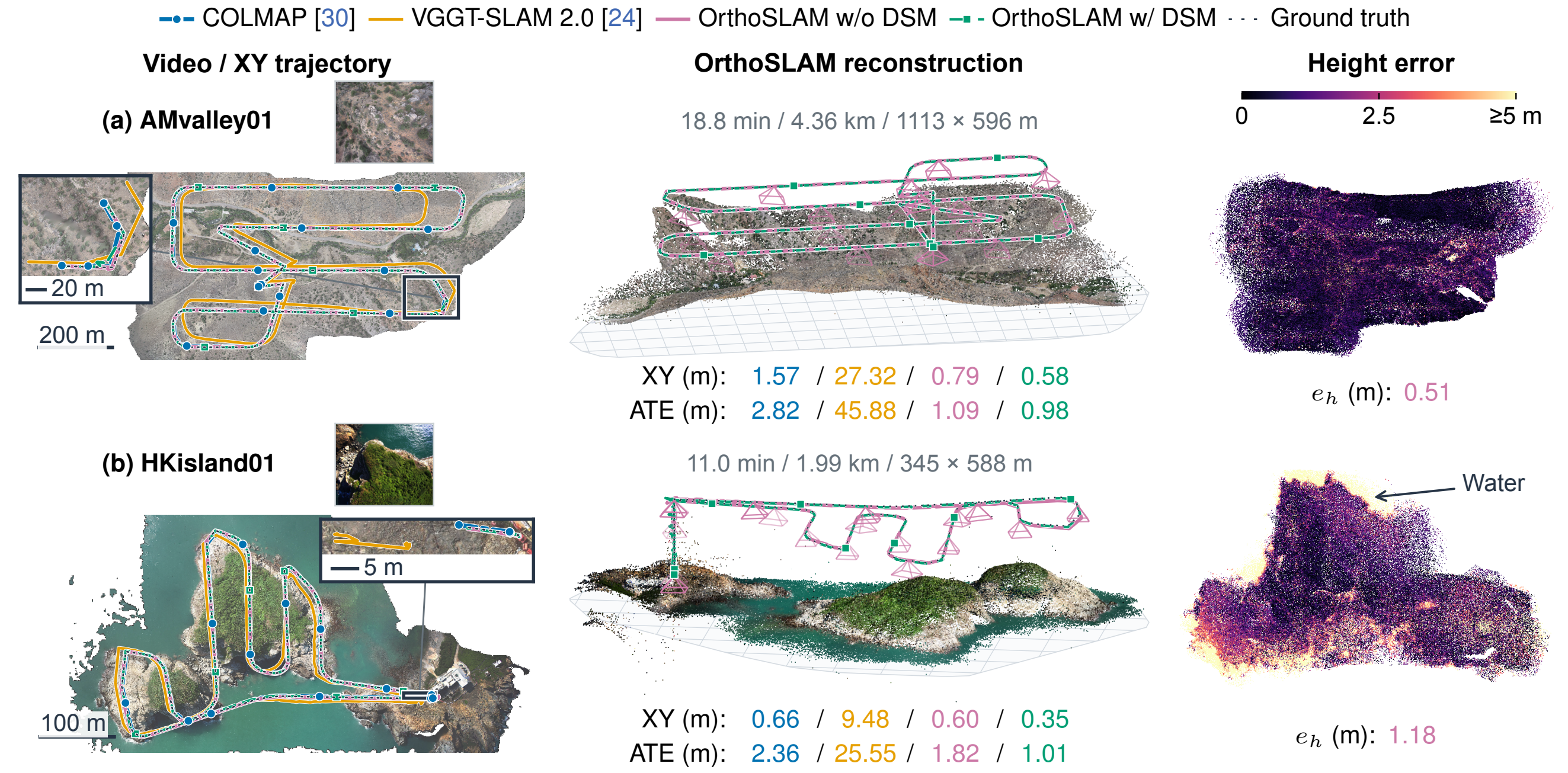

\paragraph{Baselines.}
We compare the reconstruction alignment, pose fusion, and joint estimation approaches discussed in \cref{sec:related}.
Among methods without a DSM, COLMAP~\cite{schoenberger2016sfm}, VGGT-SLAM 2.0~\cite{maggio2026vggtslam2}, and VidMap~\cite{pataki2026vidmap} first reconstruct the flight, which we then post hoc align to DOP matches using a Sim(3) similarity transform.
ORB-SLAM3~\cite{orbslam3} also incorporates the IMU and maintains metric scale through SE(3) rigid alignment.
These alignments use prior-guided crops and one reference camera height to establish the vertical origin.
On the same COLMAP reconstruction, we evaluate Larsson et al.'s generalized camera alignment~\cite{larsson2021} and Kume et al.'s DOP-constrained BA~\cite{kume2015}. The latter receives gravity and simulated XYZ positions with independent Gaussian noise (\mbox{$\sigma=10$\,m} per axis).
Mao et al.~\cite{mao2022} fuse VINS-Mono, map matching, and heading measurements in a pose graph.

To compare with methods that take in scene heights, we lift the matches to 3D using a DSM.
COLMAP uses them as ground control points (GCPs).
OrthoTrack~\cite{orthotrack} uses its Precise matching configuration and initializes through global map search without a starting-pose prior.
We also match video keyframes to DOP with RoMa v2 Turbo to get the pose anchors for the completed DROID-SLAM~\cite{droidslam} and DPVO~\cite{dpvo} trajectories.
COLMAP-based methods and VGGT-SLAM 2.0 use 1\,Hz images with poses interpolated to input timestamps. Others use native-rate video.

\paragraph{Evaluation protocol.}
All OrthoSLAM result tables use the starting-pose prior, except the initialization study in \cref{tab:prior_free_startup}.
The prior guides map matching. The first pose is estimated from the matches.
We evaluate each method at the same recorded timestamps (frame 0 on UAVScenes/MovingDrone and frame 50 ($\sim$5\,s) on MultiFly) right through to the end of the flight.
For OrthoSLAM, we report causal and final poses (\cref{fig:window-operation}).
An initial reference camera elevation supplies the common vertical offset for geographic evaluation.

\paragraph{Metrics.}
We report localization and reconstruction metrics~\cite{orthotrack,pataki2026vidmap}.
R@5 is the percentage of frames with 3D position error and rotation error below 5\,m and $5^\circ$, respectively.
$\mathrm{AUC}_{10}$ is the normalized area under the translation recall curve up to 10\,m, in percent.
We average both equally over all flights, counting missing poses as zero.
We also report median horizontal error (XY) and absolute trajectory error (ATE), the RMSE of 3D position in map coordinates, both in meters.
We average XY/ATE over flights with at least 80\,\% pose coverage and ATE at most 100\,m. Sequence success rate (SR) is the percentage meeting both criteria.
This broad success criterion allows substantial errors. XY/ATE can summarize different flight subsets across methods.
Reconstruction uses a common 0.25\,m grid of valid reference heights projecting into at least two evaluation images.
At each location, we take the highest reconstructed point.
For each flight, $e_h$ (m) is the median absolute height error where reconstruction is present. $C_1$ is the percentage of evaluated grid locations reconstructed within 1\,m of the reference height, counting missing predictions as failures.
We average $e_h$ over flights with reconstructed heights in the evaluation area and $C_1$ over all flights.

\subsection{Georeferenced localization}
\label{sec:geopose}
\Cref{tab:pose_dsm_free} compares complete systems with their respective matchers and sensor inputs.
Across all three datasets, \slammethod\ achieves the highest R@5 among methods without a DSM, with near-meter XY errors.
SR reaches 100\,\% on all three datasets.
Compared with COLMAP, we obtain substantially lower XY and ATE on MovingDrone and MultiFly, while accuracy on UAVScenes is comparable.
Our higher MultiFly R@5 than VidMap further demonstrates stronger joint position and orientation accuracy across all flights.
Our non-causal final poses improve ATE and $\mathrm{AUC}_{10}$ across datasets, with a small increase in MultiFly XY from 1.03 to 1.06\,m.

The same estimator also benefits from DSM heights, achieving submeter XY errors and 100\,\% SR on every dataset.
With the stated sensor and initialization inputs, we outperform OrthoTrack in XY, ATE and $\mathrm{AUC}_{10}$ on UAVScenes and MultiFly, while achieving comparable R@5 and ATE on MovingDrone.
MultiFly SR is 100\,\% versus 25\,\% for OrthoTrack.
\slammethod\ provides accurate online localization without a DSM, while incorporating DSM heights further improves horizontal accuracy across all three datasets.

\begin{table}[t]
\centering\footnotesize\setlength{\tabcolsep}{2pt}
\renewcommand{\arraystretch}{1.08}
\caption{\textbf{DOP date and resolution ablations on MultiFly~\cite{multifly2026}.} Defaults: \cref{tab:pose_dsm_free}'s causal results. Matched map footprints. SR/R@5 colors as in \cref{tab:fixed_start_main}. XY (m), rates (\%). Successful subsets can differ.}
\label{tab:map_quality_main}
\label{tab:map_date_main}
\input{tables/main_map_quality}
\end{table}

\begin{table}[t]
\centering\fontsize{7.5}{8.6}\selectfont\setlength{\tabcolsep}{0.5pt}
\renewcommand{\arraystretch}{1.08}
\caption{\textbf{Prior-assisted and retrieval-based initialization.} IR@5s (\%): flights reaching a causal pose with XY${}<5$\,m and rotation error${}<5^\circ$ within 5\,s of the requested video start. XY (m), R@5 (\%). Blue rate ranks as in \cref{tab:pose_dsm_free}.}
\label{tab:prior_free_startup}
\input{tables/main_startup}
\vspace{-8pt}
\end{table}

\subsection{Geometry estimation}
\label{sec:reconstruction_evaluation}
We evaluate sparse reconstruction and offline multi-view stereo (MVS)~\cite{schoenberger2016mvs} using \cref{tab:pose_dsm_free}'s settings, initialization, and final poses.
COLMAP uses identical MVS images, settings, and evaluation areas.

OrthoSLAM reconstructs sparse geometry with approximately 2\,m height error across all three datasets (\cref{tab:reconstruction_scene,fig:qualitative_localization}).
Densification improves height accuracy on UAVScenes and MovingDrone and increases coverage within 1\,m on all three datasets.
On MultiFly, height error increases slightly, potentially reflecting its larger pose errors.
Nevertheless, OrthoSLAM + MVS achieves lower height error than COLMAP + MVS across all datasets, particularly MultiFly (2.42 versus 14.98\,m), consistent with its more accurate poses (\cref{tab:pose_dsm_free}).
COLMAP + MVS has higher coverage within 1\,m on UAVScenes and MultiFly, but higher median height errors over reconstructed locations.

\subsection{Sensor ablations}
\label{sec:ladder}
We remove continuing inertial or relative-altitude inputs, or both, after the same estimated initialization as \cref{tab:pose_dsm_free}.
Without altitude input, \cref{eq:map-pose} keeps each keyframe's height near the estimate stored when its map-based pose was accepted.

\Cref{tab:fixed_start_main} shows that using both cues gives the highest recall on UAVScenes and MultiFly.
Without relative altitude, UAVScenes recall drops by 44.9 percentage points despite similar XY error.
This is consistent with its role in constraining vertical drift and tilt.
On MultiFly, removing either cue sharply reduces recall, and removing both yields zero SR.
On MovingDrone, altitude alone gives a small improvement in XY and recall.
Thus, the two cues provide complementary benefits on the real datasets.

\subsection{Map and initialization sensitivity}
\label{sec:startup_ablation}
\paragraph{Changing the orthophoto.}
On MultiFly, we vary DOP date and resolution. Downsampling keeps scene content fixed.
Both studies reuse \cref{tab:pose_dsm_free}'s default runs, estimated initial poses, map matches, and landmarks, varying only the DOP for subsequent matching.
\Cref{tab:map_quality_main} shows poorer localization with older DOPs, especially 2016.
Coarser DOPs reduce SR, but successful flights retain XY errors of 1.18\,m and 2.13\,m at 0.50 and 1.50\,m/pixel, respectively.
These trends are consistent with weaker matches under scene changes or coarser sampling, which also limits anchor precision.
Date comparisons reflect changes in scene semantics, seasonal appearance, and image production.

\paragraph{Initialization strategies.}
Retrieval-based startup searches the supplied maps without position, heading, or AGL priors (\cref{sec:application}), using MovingDrone's first frame and VIO keyframes on UAVScenes and MultiFly.

Without a pose prior, all UAVScenes flights initialize correctly within 5\,s of video, compared with 70.0\,\% on MovingDrone and 62.5\,\% on MultiFly (\cref{tab:prior_free_startup}).
Delayed retrieval also recovers MultiFly flights beyond this window.
The largest full-flight recall drop occurs on MovingDrone, where first-frame retrieval leaves ambiguous starts.

\vspace{-6pt}
\paragraph{Runtime.}
OrthoSLAM timing on MovingDrone yields 13.3/27.3\,frames/s synchronously/asynchronously (A40, four CPU cores, initialization excluded).
The supplement details the time analysis.

\subsection{Limitations}
\slammethod\ depends on reliable image-to-map correspondences, a common requirement in orthophoto-based localization~\cite{orthotrack,ortholoc}.
Changes in scene semantics or appearance can prevent reliable map matching.
Initialization can fail or accept incorrect matches, making a starting-pose prior especially useful early in a flight.
Replacing the pre-trained matcher with SIFT~\cite{lowe2004sift} could reduce GPU dependence.

%% file: tables/dataset_overview.tex
\begin{tabular*}{\columnwidth}{@{\extracolsep{\fill}}lrrrrrc@{}}
\toprule
Dataset & Flights & \shortstack{Input\\(fps)} & \shortstack{Duration\\(min)} & \shortstack{Path\\(km)} & \shortstack{Speed\\(m/s)} & \shortstack{DOP/DSM\\(m)} \\
\midrule
UAVScenes~\cite{uavscenes2025} & 18 & $\sim 10$ & 9.8 & 2.68 & 4.9 & 0.10/0.10 \\
MovingDrone~\cite{orthotrack} & 10 & 30 & 0.8 & 0.59 & 16.0 & 0.20/0.20 \\
MultiFly~\cite{multifly2026} & 8 & $\sim 10$ & 11.2 & 1.61 & 2.4 & 0.20/1.00 \\
\bottomrule
\end{tabular*}

%% file: tables/pose_main_grouped.tex
\begin{tabular*}{\textwidth}{@{\extracolsep{\fill}}lc!{\hspace{3pt}}crrrrr!{\hspace{.35em}}rrrrr!{\hspace{.35em}}rrrrr@{}}
\toprule
 & & & \multicolumn{5}{c}{\textbf{UAVScenes}~\cite{uavscenes2025}} & \multicolumn{5}{c}{\textbf{MovingDrone}~\cite{orthotrack}} & \multicolumn{5}{c}{\textbf{MultiFly}~\cite{multifly2026}}  \\
\cmidrule(lr){4-8}\cmidrule(lr){9-13}\cmidrule(l){14-18}
Method & \shortstack{Post-hoc\\align.} & Inertial & SR$\uparrow$ & R@5$\uparrow$ & $\mathrm{AUC}_{10}\uparrow$ & XY$\downarrow$ & ATE$\downarrow$ & SR$\uparrow$ & R@5$\uparrow$ & $\mathrm{AUC}_{10}\uparrow$ & XY$\downarrow$ & ATE$\downarrow$ & SR$\uparrow$ & R@5$\uparrow$ & $\mathrm{AUC}_{10}\uparrow$ & XY$\downarrow$ & ATE$\downarrow$  \\
\midrule
\rowcolor{tableHeader}\multicolumn{18}{l}{\raisebox{-0.12em}{\includegraphics[height=.95em]{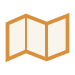}}\ \textit{Without a DSM}}  \\
Kume et al.~\cite{kume2015} (SIFT) & $\checkmark$ & $\checkmark{}^{\dagger}$ & \cellcolor{bestcell}\textbf{100.0} & 88.6 & 80.1 & \cellcolor{thirdcell}1.01 & 2.71 & 0.0 & 0.0 & 0.0 & -- & -- & 50.0 & 24.6 & 26.6 & 6.60 & 18.69 \\
Kume et al.~\cite{kume2015} (FlexGlue) & $\checkmark$ & $\checkmark{}^{\dagger}$ & \cellcolor{bestcell}\textbf{100.0} & \cellcolor{thirdcell}93.2 & \cellcolor{bestcell}\textbf{82.6} & \cellcolor{secondcell}0.88 & \cellcolor{bestcell}\textbf{2.10} & \cellcolor{secondcell}90.0 & 18.2 & 22.7 & 6.71 & 10.95 & \cellcolor{bestcell}\textbf{100.0} & 23.1 & 33.4 & 3.56 & 12.99 \\
COLMAP~\cite{schoenberger2016sfm} & $\checkmark$ & $\times$ & \cellcolor{bestcell}\textbf{100.0} & 89.9 & 78.6 & 1.05 & 2.40 & \cellcolor{secondcell}90.0 & 53.3 & 49.2 & 3.77 & \cellcolor{thirdcell}5.46 & \cellcolor{secondcell}87.5 & \cellcolor{thirdcell}60.2 & 52.7 & 6.96 & 13.36 \\
COLMAP + Larsson \cite{larsson2021} & $\checkmark$ & $\times$ & \cellcolor{bestcell}\textbf{100.0} & 84.9 & 74.6 & 1.70 & 3.36 & \cellcolor{secondcell}90.0 & 48.3 & 44.2 & 6.03 & 8.45 & \cellcolor{bestcell}\textbf{100.0} & 35.4 & 36.8 & 2.35 & 14.43 \\
ORB-SLAM3~\cite{orbslam3} & $\checkmark$ & $\checkmark$ & 11.1 & 0.3 & 0.4 & 10.97 & 32.25 & 10.0 & 1.1 & 2.7 & 20.08 & 34.08 & 0.0 & 0.0 & 0.0 & -- & -- \\
VGGT-SLAM 2.0~\cite{maggio2026vggtslam2} & $\checkmark$ & $\times$ & \cellcolor{secondcell}94.4 & 3.3 & 5.6 & 16.08 & 34.10 & \cellcolor{thirdcell}80.0 & 1.6 & 2.8 & 19.45 & 34.74 & \cellcolor{thirdcell}75.0 & 0.0 & 5.9 & 11.88 & 22.72 \\
VidMap~\cite{pataki2026vidmap}$^{*}$ & $\checkmark$ & $\times$ & \cellcolor{thirdcell}72.2 & 66.5 & 62.4 & \cellcolor{bestcell}\textbf{0.81} & 2.32 & \cellcolor{bestcell}\textbf{100.0} & \cellcolor{thirdcell}82.4 & \cellcolor{thirdcell}73.7 & \cellcolor{thirdcell}1.77 & 6.84 & \cellcolor{thirdcell}75.0 & \cellcolor{secondcell}67.7 & \cellcolor{thirdcell}61.7 & \cellcolor{thirdcell}1.11 & \cellcolor{bestcell}\textbf{2.00} \\
Mao et al.~\cite{mao2022} & $\times$ & $\checkmark{}^{\ddagger}$ & 16.7 & 6.3 & 11.5 & 1.99 & 48.52 & 0.0 & 0.9 & 1.4 & -- & -- & 0.0 & 2.6 & 5.0 & -- & -- \\
\midrule[0.15pt]
\textbf{OrthoSLAM} (causal) & $\times$ & $\checkmark$ & \cellcolor{bestcell}\textbf{100.0} & \cellcolor{secondcell}97.3 & \cellcolor{thirdcell}81.1 & 1.08 & \cellcolor{thirdcell}2.28 & \cellcolor{bestcell}\textbf{100.0} & \cellcolor{bestcell}\textbf{97.6} & \cellcolor{secondcell}82.5 & \cellcolor{secondcell}1.31 & \cellcolor{secondcell}2.14 & \cellcolor{bestcell}\textbf{100.0} & \cellcolor{bestcell}\textbf{97.3} & \cellcolor{secondcell}78.2 & \cellcolor{bestcell}\textbf{1.03} & \cellcolor{thirdcell}3.28 \\
\textbf{OrthoSLAM} (final) & $\times$ & $\checkmark$ & \cellcolor{bestcell}\textbf{100.0} & \cellcolor{bestcell}\textbf{97.6} & \cellcolor{secondcell}81.9 & 1.03 & \cellcolor{secondcell}2.15 & \cellcolor{bestcell}\textbf{100.0} & \cellcolor{secondcell}97.5 & \cellcolor{bestcell}\textbf{83.6} & \cellcolor{bestcell}\textbf{1.22} & \cellcolor{bestcell}\textbf{2.00} & \cellcolor{bestcell}\textbf{100.0} & \cellcolor{bestcell}\textbf{97.3} & \cellcolor{bestcell}\textbf{78.7} & \cellcolor{secondcell}1.06 & \cellcolor{secondcell}3.23 \\

\midrule
\rowcolor{tableHeader}\multicolumn{18}{l}{\raisebox{-0.12em}{\includegraphics[height=.95em]{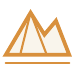}}\ \textit{With a DSM}}  \\
COLMAP~\cite{schoenberger2016sfm} + GCP & $\checkmark$ & $\times$ & \cellcolor{bestcell}\textbf{100.0} & 94.3 & 81.4 & 0.98 & \cellcolor{thirdcell}2.04 & \cellcolor{secondcell}90.0 & 88.9 & 86.1 & \cellcolor{bestcell}\textbf{0.22} & \cellcolor{bestcell}\textbf{0.35} & \cellcolor{bestcell}\textbf{100.0} & \cellcolor{thirdcell}71.6 & \cellcolor{thirdcell}62.6 & \cellcolor{bestcell}\textbf{0.49} & \cellcolor{thirdcell}11.42 \\
DROID-SLAM~\cite{droidslam} & $\checkmark$ & $\times$ & \cellcolor{secondcell}88.9 & 81.6 & 71.7 & 1.09 & 6.18 & \cellcolor{bestcell}\textbf{100.0} & 96.9 & 86.6 & 0.68 & 5.42 & \cellcolor{thirdcell}12.5 & 32.6 & 30.7 & \cellcolor{secondcell}0.50 & 22.20 \\
DPVO~\cite{dpvo} & $\checkmark$ & $\times$ & \cellcolor{secondcell}88.9 & 84.1 & 73.5 & \cellcolor{thirdcell}0.66 & 5.15 & \cellcolor{bestcell}\textbf{100.0} & 93.7 & 83.1 & 0.83 & 7.52 & \cellcolor{thirdcell}12.5 & 33.0 & 31.1 & \cellcolor{thirdcell}0.52 & 27.64 \\
OrthoTrack \cite{orthotrack} & $\times$ & $\times$ & \cellcolor{bestcell}\textbf{100.0} & \cellcolor{bestcell}\textbf{99.4} & \cellcolor{thirdcell}85.5 & \cellcolor{secondcell}0.63 & 3.31 & \cellcolor{bestcell}\textbf{100.0} & \cellcolor{secondcell}99.6 & \cellcolor{bestcell}\textbf{94.0} & \cellcolor{secondcell}0.32 & 0.84 & \cellcolor{secondcell}25.0 & 39.1 & 35.5 & 0.80 & 54.41 \\
\midrule[0.15pt]
\textbf{OrthoSLAM} (causal) & $\times$ & $\checkmark$ & \cellcolor{bestcell}\textbf{100.0} & \cellcolor{secondcell}99.3 & \cellcolor{secondcell}88.9 & \cellcolor{bestcell}\textbf{0.52} & \cellcolor{secondcell}1.22 & \cellcolor{bestcell}\textbf{100.0} & \cellcolor{bestcell}\textbf{99.7} & \cellcolor{thirdcell}93.4 & 0.44 & \cellcolor{thirdcell}0.82 & \cellcolor{bestcell}\textbf{100.0} & \cellcolor{secondcell}95.1 & \cellcolor{secondcell}85.3 & 0.68 & \cellcolor{secondcell}3.29 \\
\textbf{OrthoSLAM} (final) & $\times$ & $\checkmark$ & \cellcolor{bestcell}\textbf{100.0} & \cellcolor{thirdcell}98.7 & \cellcolor{bestcell}\textbf{89.1} & \cellcolor{bestcell}\textbf{0.52} & \cellcolor{bestcell}\textbf{1.21} & \cellcolor{bestcell}\textbf{100.0} & \cellcolor{thirdcell}99.4 & \cellcolor{secondcell}93.6 & \cellcolor{thirdcell}0.42 & \cellcolor{secondcell}0.79 & \cellcolor{bestcell}\textbf{100.0} & \cellcolor{bestcell}\textbf{95.7} & \cellcolor{bestcell}\textbf{85.8} & 0.66 & \cellcolor{bestcell}\textbf{3.20} \\

\bottomrule
\end{tabular*}

%% file: tables/main_height.tex
\begin{tabular}{@{}lrr@{\hspace{5pt}}rr@{\hspace{5pt}}rr@{}}
\toprule
 & \multicolumn{2}{c}{UAVScenes~\cite{uavscenes2025}} & \multicolumn{2}{c}{MovingDrone~\cite{orthotrack}} & \multicolumn{2}{c}{MultiFly~\cite{multifly2026}} \\
\cmidrule(lr){2-3}\cmidrule(lr){4-5}\cmidrule(lr){6-7}
Surface source & $e_h\downarrow$ & $C_1\uparrow$ & $e_h\downarrow$ & $C_1\uparrow$ & $e_h\downarrow$ & $C_1\uparrow$ \\
\midrule
OrthoSLAM sparse & \cellcolor{thirdcell}2.01 & \cellcolor{thirdcell}1.4 & \cellcolor{secondcell}1.88 & \cellcolor{thirdcell}0.7 & \cellcolor{bestcell}\textbf{1.95} & \cellcolor{thirdcell}1.0 \\
OrthoSLAM + MVS & \cellcolor{bestcell}\textbf{1.31} & \cellcolor{secondcell}16.0 & \cellcolor{bestcell}\textbf{1.50} & \cellcolor{bestcell}\textbf{5.6} & \cellcolor{secondcell}2.42 & \cellcolor{secondcell}2.7 \\
COLMAP + MVS & \cellcolor{secondcell}1.88 & \cellcolor{bestcell}\textbf{17.3} & \cellcolor{thirdcell}3.83 & \cellcolor{secondcell}3.7 & \cellcolor{thirdcell}14.98 & \cellcolor{bestcell}\textbf{17.2} \\
\bottomrule
\end{tabular}

%% file: tables/main_ablation.tex
\begin{tabular*}{\columnwidth}{@{\extracolsep{\fill}}lrrr@{\hspace{4pt}}rrr@{\hspace{4pt}}rrr@{}}
\toprule
 & \multicolumn{3}{c}{UAVScenes~\cite{uavscenes2025}} & \multicolumn{3}{c}{MovingDrone~\cite{orthotrack}} & \multicolumn{3}{c}{MultiFly~\cite{multifly2026}} \\
\cmidrule(lr){2-4}\cmidrule(lr){5-7}\cmidrule(lr){8-10}
Sensors & SR$\uparrow$ & XY$\downarrow$ & R@5$\uparrow$ & SR$\uparrow$ & XY$\downarrow$ & R@5$\uparrow$ & SR$\uparrow$ & XY$\downarrow$ & R@5$\uparrow$ \\
\midrule
\textbf{Default} & \textbf{100.0} & \textbf{1.08} & \textbf{97.3} & \textbf{100.0} & \textbf{1.31} & \textbf{97.6} & \textbf{100.0} & \textbf{1.03} & \textbf{97.3} \\
IMU only & 0.0 & 0.00 & \cellcolor{worsecell!100!white}-44.9 & 0.0 & \cellcolor{worsecell!100!white}+0.38 & \cellcolor{worsecell!100!white}-9.2 & 0.0 & \cellcolor{worsecell!17!white}+0.32 & \cellcolor{worsecell!71!white}-59.6 \\
Altitude only & \cellcolor{worsecell!100!white}-38.9 & \cellcolor{bettercell!100!white}-0.17 & \cellcolor{worsecell!51!white}-19.7 & 0.0 & \cellcolor{bettercell!32!white}-0.09 & \cellcolor{bettercell!30!white}+1.8 & \cellcolor{worsecell!67!white}-62.5 & \cellcolor{worsecell!100!white}+5.62 & \cellcolor{worsecell!86!white}-74.0 \\
Neither & \cellcolor{worsecell!87!white}-33.3 & \cellcolor{worsecell!100!white}+0.17 & \cellcolor{worsecell!100!white}-45.0 & 0.0 & \cellcolor{worsecell!71!white}+0.25 & \cellcolor{worsecell!29!white}-1.8 & \cellcolor{worsecell!100!white}-100.0 & -- & \cellcolor{worsecell!100!white}-88.4 \\
\bottomrule
\end{tabular*}

%% file: figures/qualitative_results_layout.tex
\begin{tikzpicture}
\node[anchor=south west,inner sep=0] (plot) at (0,0) {\includegraphics[width=\textwidth]{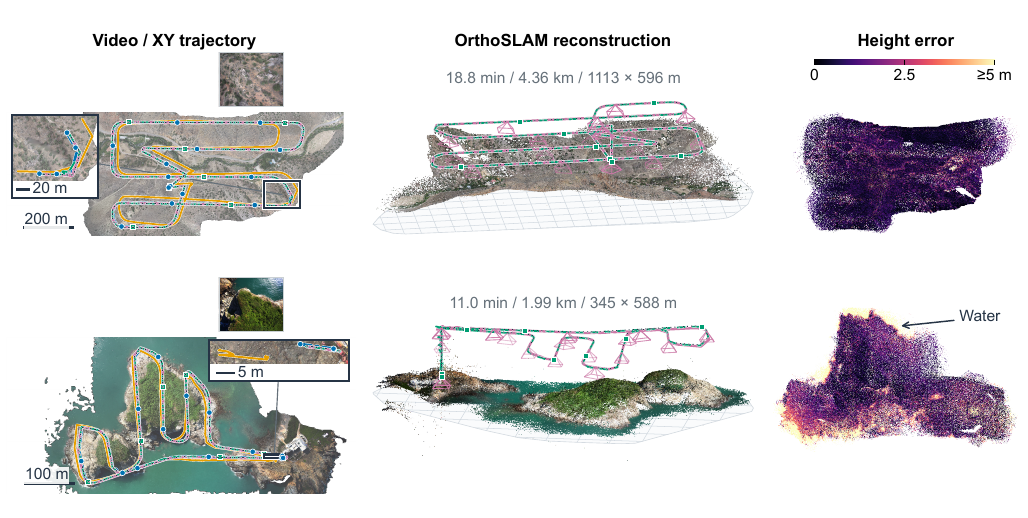}};
\begin{scope}[x={(plot.south east)},y={(plot.north west)}]
\node[anchor=north,inner sep=0,font={\sffamily\fontsize{7.9}{9.085}\selectfont}] at (0.50000,0.99200) {\tikz[baseline=-.5ex]{\draw[line width=1.3pt,draw={rgb,255:red,0;green,114;blue,178},dash pattern=on 4pt off 1.3pt on 1pt off 1.3pt] (0,0)--(11pt,0);\filldraw[fill={rgb,255:red,0;green,114;blue,178},draw=white,line width=.3pt] (5.5pt,0) circle (1.35pt);}\hspace{2pt}COLMAP~\cite{schoenberger2016sfm}\hspace{0.45em}\tikz[baseline=-.5ex]{\draw[line width=0.9pt,draw={rgb,255:red,230;green,159;blue,0}] (0,0)--(11pt,0);}\hspace{2pt}VGGT-SLAM 2.0~\cite{maggio2026vggtslam2}\hspace{0.45em}\tikz[baseline=-.5ex]{\draw[line width=1.1pt,draw={rgb,255:red,204;green,121;blue,167}] (0,0)--(11pt,0);}\hspace{2pt}OrthoSLAM w/o DSM\hspace{0.45em}\tikz[baseline=-.5ex]{\draw[line width=0.8pt,draw={rgb,255:red,0;green,158;blue,115},dash pattern=on 5pt off 4pt] (0,0)--(11pt,0);\filldraw[fill={rgb,255:red,0;green,158;blue,115},draw=white,line width=.25pt] (4.3pt,-1.2pt) rectangle (6.7pt,1.2pt);}\hspace{2pt}OrthoSLAM w/ DSM\hspace{0.45em}\tikz[baseline=-.5ex]{\draw[line width=0.55pt,draw={rgb,255:red,38;green,52;blue,69},dash pattern=on 1pt off 3pt] (0,0)--(11pt,0);}\hspace{2pt}Ground truth};
\node[anchor=west,inner sep=0,font={\sffamily\bfseries\fontsize{7.9}{9.085}\selectfont}] at (0.06421,0.84638) {(a) AMvalley01};
\node[anchor=center,inner sep=0,font={\sffamily\fontsize{7.9}{9.085}\selectfont}] at (0.54818,0.52174) {\makebox[3.6em][r]{XY (m):}\enspace \makebox[3em]{\textcolor[HTML]{0072B2}{1.57}}\,/\,\makebox[3em]{\textcolor[HTML]{E69F00}{27.32}}\,/\,\makebox[3em]{\textcolor[HTML]{CC79A7}{0.79}}\,/\,\makebox[3em]{\textcolor[HTML]{009E73}{0.58}}};
\node[anchor=center,inner sep=0,font={\sffamily\fontsize{7.9}{9.085}\selectfont}] at (0.54818,0.47826) {\makebox[3.6em][r]{ATE (m):}\enspace \makebox[3em]{\textcolor[HTML]{0072B2}{2.82}}\,/\,\makebox[3em]{\textcolor[HTML]{E69F00}{45.88}}\,/\,\makebox[3em]{\textcolor[HTML]{CC79A7}{1.09}}\,/\,\makebox[3em]{\textcolor[HTML]{009E73}{0.98}}};
\node[anchor=center,inner sep=0,font={\sffamily\fontsize{7.9}{9.085}\selectfont}] at (0.88175,0.50145) {$e_h$ (m):\enspace \textcolor[HTML]{CC79A7}{0.51}};
\node[anchor=west,inner sep=0,font={\sffamily\bfseries\fontsize{7.9}{9.085}\selectfont}] at (0.06421,0.41159) {(b) HKisland01};
\node[anchor=center,inner sep=0,font={\sffamily\fontsize{7.9}{9.085}\selectfont}] at (0.54818,0.08696) {\makebox[3.6em][r]{XY (m):}\enspace \makebox[3em]{\textcolor[HTML]{0072B2}{0.66}}\,/\,\makebox[3em]{\textcolor[HTML]{E69F00}{9.48}}\,/\,\makebox[3em]{\textcolor[HTML]{CC79A7}{0.60}}\,/\,\makebox[3em]{\textcolor[HTML]{009E73}{0.35}}};
\node[anchor=center,inner sep=0,font={\sffamily\fontsize{7.9}{9.085}\selectfont}] at (0.54818,0.04348) {\makebox[3.6em][r]{ATE (m):}\enspace \makebox[3em]{\textcolor[HTML]{0072B2}{2.36}}\,/\,\makebox[3em]{\textcolor[HTML]{E69F00}{25.55}}\,/\,\makebox[3em]{\textcolor[HTML]{CC79A7}{1.82}}\,/\,\makebox[3em]{\textcolor[HTML]{009E73}{1.01}}};
\node[anchor=center,inner sep=0,font={\sffamily\fontsize{7.9}{9.085}\selectfont}] at (0.87153,0.06667) {$e_h$ (m):\enspace \textcolor[HTML]{CC79A7}{1.18}};
\end{scope}
\end{tikzpicture}

%% file: tables/main_map_quality.tex
\begin{tabular}{@{}lrrr c lrrr@{}}
\toprule
\multicolumn{4}{@{}c}{DOP age} & & \multicolumn{4}{c@{}}{Resolution} \\
\cmidrule(r){1-4} \cmidrule(l){6-9}
DOP year & SR$\uparrow$ & XY$\downarrow$ & R@5$\uparrow$ & & m/pixel & SR$\uparrow$ & XY$\downarrow$ & R@5$\uparrow$ \\
\midrule
\textbf{2026} & \textbf{100.0} & 1.03 & \textbf{97.3} & & \textbf{0.20} & \textbf{100.0} & 1.03 & \textbf{97.3} \\
2022 & \cellcolor{worsecell!34!white}87.5 & 1.12 & \cellcolor{worsecell!32!white}82.5 & & 0.50 & \cellcolor{worsecell!41!white}87.5 & 1.18 & \cellcolor{worsecell!29!white}91.1 \\
2016 & \cellcolor{worsecell!100!white}50.0 & 9.50 & \cellcolor{worsecell!100!white}32.8 & & 1.50 & \cellcolor{worsecell!100!white}62.5 & 2.13 & \cellcolor{worsecell!100!white}65.5 \\
\bottomrule
\end{tabular}

%% file: tables/main_startup.tex
\begin{tabular*}{\columnwidth}{@{\extracolsep{\fill}}lrrr@{\hspace{3pt}}rrr@{\hspace{3pt}}rrr@{}}
\toprule
 & \multicolumn{3}{c}{UAVScenes~\cite{uavscenes2025}} & \multicolumn{3}{c}{MovingDrone~\cite{orthotrack}} & \multicolumn{3}{c}{MultiFly~\cite{multifly2026}} \\
\cmidrule(lr){2-4}\cmidrule(lr){5-7}\cmidrule(lr){8-10}
Initialization & IR@5s$\uparrow$ & XY$\downarrow$ & R@5$\uparrow$ & IR@5s$\uparrow$ & XY$\downarrow$ & R@5$\uparrow$ & IR@5s$\uparrow$ & XY$\downarrow$ & R@5$\uparrow$ \\
\midrule
Prior-assisted & 100.0 & 1.08 & \cellcolor{bestcell}\textbf{97.3} & \cellcolor{bestcell}\textbf{90.0} & 1.31 & \cellcolor{bestcell}\textbf{97.6} & \cellcolor{bestcell}\textbf{87.5} & 1.03 & \cellcolor{bestcell}\textbf{97.3} \\
Retrieval & 100.0 & 1.03 & \cellcolor{secondcell}93.4 & \cellcolor{secondcell}70.0 & 4.56 & \cellcolor{secondcell}71.3 & \cellcolor{secondcell}62.5 & 1.06 & \cellcolor{secondcell}90.5 \\
\bottomrule
\end{tabular*}

%% file: sections/06_conclusion.tex
\section{Conclusion}
In this work, we show how an orthophoto alone can anchor a growing UAV reconstruction while video recovers the missing scene heights.
With OrthoSLAM, we realize this joint estimation online and achieve near-meter horizontal accuracy across three datasets.
We couple observations across views using shared landmark heights and analyze how terrain relief, gravity, and relative altitude measurements help constrain tilt.
Accurate GNSS-free localization for UAVs is an important step toward autonomous systems, providing a much-needed positioning backup when GNSS is unavailable. Relying on as little external information enables widespread use across the globe.

%% file: supplement/content.tex
\appendix
\setcounter{figure}{0}
\setcounter{table}{0}
\setcounter{equation}{0}
\renewcommand{\thefigure}{S\arabic{figure}}
\renewcommand{\thetable}{S\arabic{table}}
\renewcommand{\theequation}{S\arabic{equation}}
\renewcommand{\theHfigure}{supp.\arabic{figure}}
\renewcommand{\theHtable}{supp.\arabic{table}}
\renewcommand{\theHequation}{supp.\arabic{equation}}
\crefname{appendix}{Sec.}{Secs.}
\Crefname{appendix}{Section}{Sections}

\captionsetup[table]{position=top,skip=4pt}
\captionsetup[figure]{skip=4pt,hypcap=false}
\Urlmuskip=0mu\relax
\interfootnotelinepenalty=10000

\renewcommand{\topfraction}{0.95}
\renewcommand{\dbltopfraction}{0.95}
\renewcommand{\bottomfraction}{0.8}
\renewcommand{\textfraction}{0.05}
\renewcommand{\floatpagefraction}{0.8}
\renewcommand{\dblfloatpagefraction}{0.8}

\setlength{\textfloatsep}{10pt plus 2pt minus 1pt}
\setlength{\dbltextfloatsep}{10pt plus 2pt minus 1pt}
\setlength{\floatsep}{9pt plus 2pt minus 1pt}
\setlength{\dblfloatsep}{9pt plus 2pt minus 1pt}

\setcounter{topnumber}{3}\setcounter{dbltopnumber}{3}\setcounter{totalnumber}{5}
\makeatletter
\setlength{\@fptop}{0pt}\setlength{\@dblfptop}{0pt}
\setlength{\@fpsep}{12pt plus 2pt minus 2pt}\setlength{\@dblfpsep}{12pt plus 2pt minus 2pt}
\makeatother

\maketitlesupplementary
\Cref{supp:sec:geometry} gives the shared-height and tilt derivations, and \cref{supp:sec:implementation} provides implementation details.
\Cref{supp:sec:localization} reports additional results for localization and reconstruction.
\Cref{supp:sec:results} presents further ablations, and \cref{supp:sec:mapchanges} examines the effect of orthophoto date.
\Cref{supp:sec:runtime} compares runtime across methods and processing modes, and \cref{supp:sec:failures} shows drift during landing.

\paragraph{Supplementary video.} In the accompanying video, we explain the method and show results on all three datasets.

\input{supplement/sections/01_geometry}

\begin{figure*}[!t]
\centering\includegraphics[trim=0bp 3bp 0bp 4bp,clip,width=\textwidth]{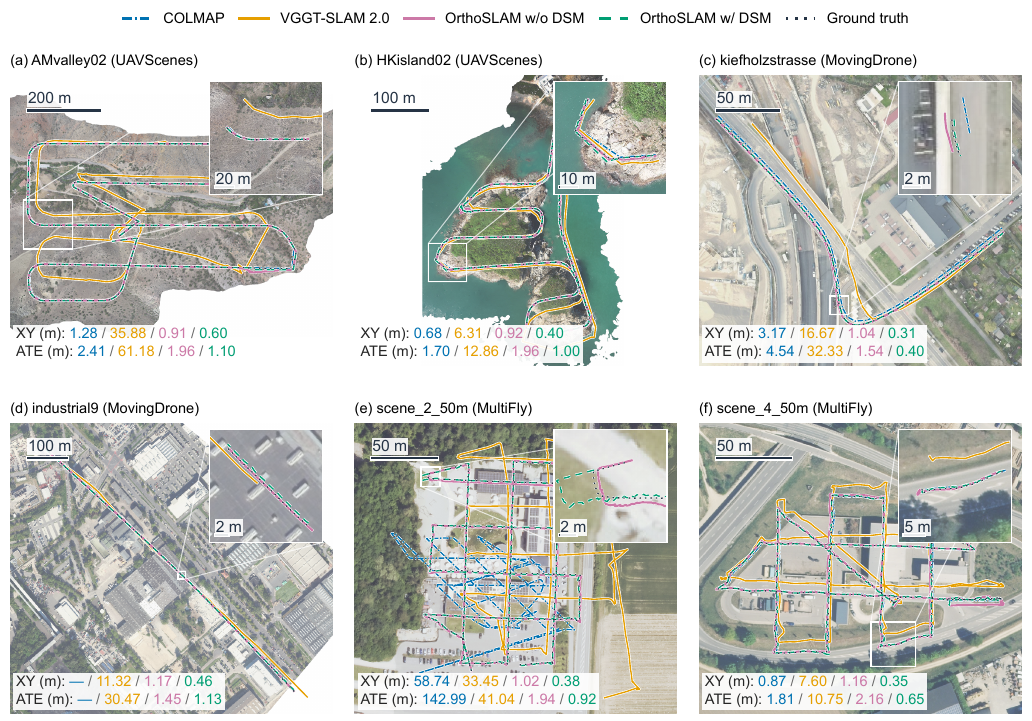}
\caption{\textbf{Georeferenced localization comparison.} We show two flights per dataset, using causal poses for OrthoSLAM.}
\label{supp:fig:trajectories}
\end{figure*}

\begin{table*}[tb]
\centering\footnotesize\setlength{\tabcolsep}{1.3pt}\renewcommand{\arraystretch}{1.0}
\caption{\textbf{Per-flight causal localization.} For each flight and metric, blue marks the better result across runs with and without a DSM. Without a DSM, every flight has XY of at most 2.31\,m and R@5 of at least 79.0\,\%.}
\label{supp:tab:flights}
\input{supplement/tables/flights}
\end{table*}

\begin{figure}[!t]
\centering\includegraphics[width=\columnwidth]{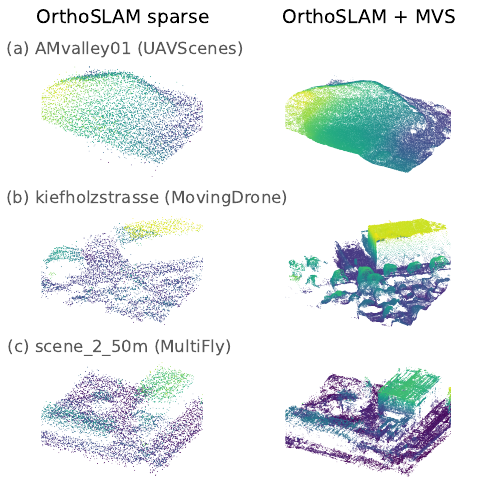}
\caption{\textbf{Paired 3D reconstructions.} MVS uses the images and estimated poses to produce denser point clouds, revealing roofs and walls in (b). Each row uses the same viewpoint and height color scale, with the vertical scale enlarged.}
\label{supp:fig:reconstruction3d_pairs}
\end{figure}

\begin{figure*}[!t]
\centering\includegraphics[width=\textwidth]{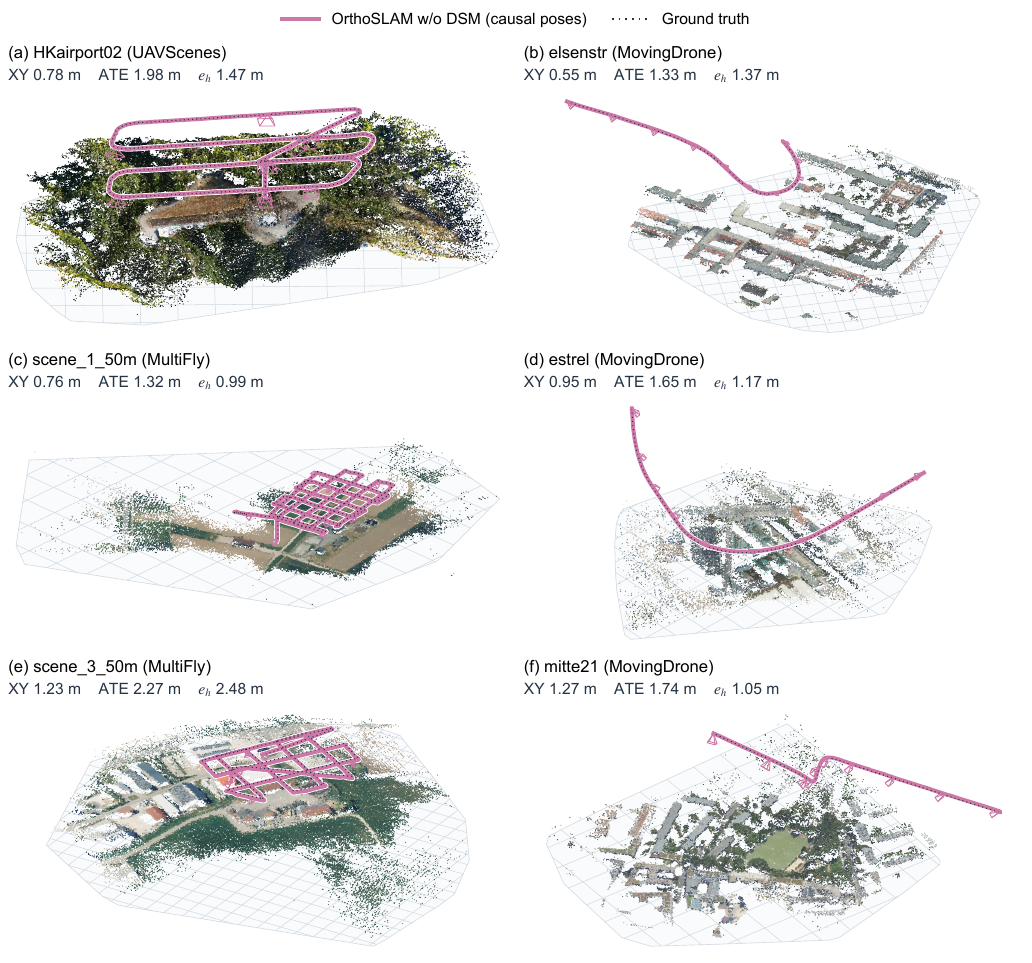}
\caption{\textbf{3D reconstructions at six additional sites.} Trajectories and pose errors are from \cref{supp:tab:flights}. Sparse landmarks from the reconstruction evaluation are shown at metric scale, with their height error $e_h$. Point colors come from the orthophoto.}
\label{supp:fig:reconstruction3d}
\end{figure*}

\input{supplement/sections/02_implementation}
\input{supplement/sections/03_localization}
\input{supplement/sections/04_reconstruction}

\input{supplement/sections/05_ablations}

\input{supplement/sections/06_map_initialization}
\input{supplement/sections/07_runtime}
\input{supplement/sections/08_failures}

\FloatBarrier

%% file: supplement/sections/01_geometry.tex
\section{Shared Heights and Tilt Derivations}
\label{supp:sec:geometry}
View $i$ has rotation $\mathbf R_i$ from camera to world and position $\mathbf C_i$. The DOP gives the horizontal coordinates $\mathbf q_j$ of landmark $\mathbf P_j$. The matrix $\mathbf A=[\mathbf I_2\;\mathbf0]$ selects horizontal coordinates, and $\e_3$ points up. We assume calibrated cameras, fixed matches, and points in front of the cameras.

\subsection{Shared heights}
In \cref{eq:map} of the main paper, each view sees the same point \mbox{$\mathbf P_j=((\mathbf q_j+\boldsymbol\delta_j)^\trans,z_j)^\trans$}. Exact map coordinates set $\boldsymbol\delta_j$ to zero, so BA keeps the horizontal coordinates fixed. For uncertain coordinates, $E_o$ penalizes the horizontal correction $\boldsymbol\delta_j$. It uses the residual of Kume et al.~\cite[Eq.~(8)]{kume2015} with a different weight.

We fix the camera poses and the horizontal coordinates of landmark $j$. Write $h=\Delta z_j$ for a trial height update. We ask how much the reprojection cost increases when all views share one update.

\begin{subequations}
\noindent\textbf{1. Approximate the residual.}
At height $z$, the residual in view $i$ is the predicted pixel minus the observed pixel, \mbox{$\mathbf r_{ij}(z)=\hat{\mathbf u}_{ij}(z)-\mathbf u_{ij}$} (main-paper \cref{sec:optimization}). The slope of the Huber loss in main-paper \cref{eq:objective} gives the local weight \mbox{$w_i=\rho'(\|\mathbf r_{ij}(z_j)\|^2)/\sigma_{\rm px}^2$}. We hold $w_i$ fixed and take a Taylor approximation at $z_j$. Up to a constant and the common factor $1/2$, the quadratic approximation to the image cost is $w_i\|\mathbf r_{ij}\|^2$.
\begin{equation}
\begin{gathered}
 \sqrt{w_i}\mathbf r_{ij}(z_j+h)\approx\mathbf e_i+\mathbf g_i h,\\
 \mathbf e_i=\sqrt{w_i}\mathbf r_{ij}(z_j),\qquad
 \mathbf g_i=\sqrt{w_i}\mathbf r'_{ij}(z_j).
\end{gathered}
\label{supp:eq:height_linearization}
\end{equation}
Here $\mathbf r'_{ij}$ is the derivative with respect to landmark height.

\needspace{3\baselineskip}
\noindent\textbf{2. Solve for one view.}
The local cost $\|\mathbf e_i+\mathbf g_i h\|^2$ has derivative $2\mathbf g_i^\trans(\mathbf e_i+\mathbf g_i h)$. For $\kappa_i=\|\mathbf g_i\|^2>0$, setting the derivative to zero gives the best update $\hat h_i$ for view $i$.
\begin{equation}
 \mathbf g_i^\trans(\mathbf e_i+\mathbf g_i\hat h_i)=0
 \;\Longrightarrow\;
 \hat h_i=-\frac{\mathbf g_i^\trans\mathbf e_i}{\kappa_i}.
\label{supp:eq:height_per_view}
\end{equation}
If $\kappa_i=0$, the linearized cost is constant in height and we set $\hat h_i=0$ by convention.

\noindent\textbf{3. Solve for the shared update.}
At the best update $\hat h_i$, the linearized residual in view $i$ is \mbox{$\mathbf b_i=\mathbf e_i+\mathbf g_i\hat h_i$}. Moving from $\hat h_i$ to $h$ adds $\mathbf g_i(h-\hat h_i)$ to that residual. Squaring the sum gives the cross term $2(h-\hat h_i)\mathbf g_i^\trans\mathbf b_i$. It vanishes because $\mathbf g_i^\trans\mathbf b_i=0$ by \cref{supp:eq:height_per_view}. The cost is the minimum $\|\mathbf b_i\|^2$ plus $\kappa_i(h-\hat h_i)^2$. If $\sum_i\kappa_i>0$, set the derivative of the total cost to zero to find the shared update $\bar h$.
\begin{equation}
 \sum_i\kappa_i(\bar h-\hat h_i)=0
 \;\Longrightarrow\;
 \bar h=\frac{\sum_i\kappa_i\hat h_i}{\sum_i\kappa_i}.
\label{supp:eq:height_shared_update}
\end{equation}
Substituting this shared update gives
\begin{equation}
 \min_h\sum_i\|\mathbf e_i+\mathbf g_i h\|^2
 =\sum_i\|\mathbf b_i\|^2+\sum_i\kappa_i(\bar h-\hat h_i)^2.
\label{supp:eq:shared}
\end{equation}
\end{subequations}
This identity assumes undamped least squares without height priors or bounds. In \cref{supp:eq:shared}, the first sum on the right gives the cost if each view picks its own update. The second gives the extra cost of sharing one update. In \cref{supp:eq:height_shared_update}, larger $\kappa_i$ gives a view more influence on the shared update.

\subsection{Flat-scene tilt and relief}
\label{supp:sec:flat_tilt}
We now let camera poses and landmark heights vary together. Over flat ground, one height change per landmark, shared across its views, can compensate for a small common tilt of the camera poses. The map coordinates stay fixed, and the predicted pixels stay the same to first order.

\noindent\textbf{1. Keep the map coordinates fixed.}
Take the ground plane as $z=0$, so $\mathbf P_j=(X_j,Y_j,0)^\trans$. We tilt about a horizontal axis through the world origin. The rotation vector is $\varepsilon\boldsymbol\omega$, with \mbox{$\boldsymbol\omega=(\omega_x,\omega_y,0)^\trans$}. Define the skew-symmetric matrix \mbox{$\boldsymbol\Omega=[\boldsymbol\omega]_\times$} so that \mbox{$\boldsymbol\Omega\mathbf v=\boldsymbol\omega\times\mathbf v$}. Near zero, first-order terms scale with $\varepsilon$ and second-order terms with $\varepsilon^2$. The full rotation expands as \mbox{$\mathbf Q(\varepsilon)=\mathbf I+\varepsilon\boldsymbol\Omega+O(\varepsilon^2)$}.

For ground landmarks, \mbox{$\boldsymbol\Omega\mathbf P_j=(0,0,\omega_xY_j-\omega_yX_j)^\trans$} is vertical. We therefore rotate the camera orientations and centers while updating only the landmark heights.
\begin{equation}
\begin{split}
 \mathbf Q(\varepsilon)&=\exp(\varepsilon\boldsymbol\Omega),\\
 \mathbf R_i(\varepsilon)&=\mathbf Q(\varepsilon)\mathbf R_i,\quad
 \mathbf C_i(\varepsilon)=\mathbf Q(\varepsilon)\mathbf C_i,\\
 \mathbf P_j(\varepsilon)&=\mathbf P_j+\varepsilon\boldsymbol\Omega\mathbf P_j.
\end{split}
\label{supp:eq:tiltpath}
\end{equation}
The linear terms in \cref{supp:eq:tiltpath} give main-paper \cref{eq:flatnull} for rotation vector $\varepsilon\boldsymbol\omega$.

\noindent\textbf{2. Check the image projections.}
Dots denote derivatives with respect to $\varepsilon$ at zero. The expansion gives \mbox{$\dot{\mathbf Q}=\boldsymbol\Omega$}. Transposing \cref{supp:eq:tiltpath} gives \mbox{$\mathbf R_i(\varepsilon)^\trans=\mathbf R_i^\trans\mathbf Q(\varepsilon)^\trans$}. Its derivative is $-\mathbf R_i^\trans\boldsymbol\Omega$ because \mbox{$\boldsymbol\Omega^\trans=-\boldsymbol\Omega$}. The product rule then gives the derivative of the camera-frame point \mbox{$\mathbf v_{ij}=\mathbf R_i^\trans(\mathbf P_j-\mathbf C_i)$}.
\begin{equation}
\begin{split}
 \dot{\mathbf v}_{ij}
 &=-\mathbf R_i^\trans\boldsymbol\Omega(\mathbf P_j-\mathbf C_i)\\
 &\quad+\mathbf R_i^\trans(\boldsymbol\Omega\mathbf P_j-\boldsymbol\Omega\mathbf C_i)=\mathbf0.
\end{split}
\label{supp:eq:cancel}
\end{equation}
The predicted pixel \mbox{$\hat{\mathbf u}_{ij}=\pi(\mathbf K_i\mathbf v_{ij})$} depends on the tilt through $\mathbf v_{ij}$. Since \mbox{$\dot{\mathbf v}_{ij}=\mathbf0$}, the chain rule gives zero first-order change in the pixel. This cancellation holds for any landmark under the joint tilt. For landmarks on the plane, the displacement is vertical to first order, so map XY also stays fixed. A joint change of poses and heights that leaves all pixels fixed to first order is a null direction of the reprojection Jacobian.

A full rotation would move the landmark to $\mathbf Q(\varepsilon)\mathbf P_j$. To keep its map coordinates fixed, \cref{supp:eq:tiltpath} uses only the linear displacement from this rotation. The omitted terms are of order $\varepsilon^2$, so the pixels can still change at that order.

\noindent\textbf{3. Compute the camera shift.}
Shift all cameras and landmarks vertically until the first camera returns to its original height (main-paper \cref{sec:sensors}). This shift cancels from $\mathbf P_j-\mathbf C_i$ and keeps the map coordinates fixed. Let $H$ be the camera height above the plane. Before the vertical shift, \mbox{$\dot{\mathbf C}_i=\boldsymbol\Omega\mathbf C_i$}. Its first two components give the horizontal shift derivative.
\begin{equation}
 \mathbf A\dot{\mathbf C}_i=(H\omega_y,-H\omega_x)^\trans,
 \qquad\|\mathbf A\dot{\mathbf C}_i\|=|H|\|\boldsymbol\omega\|.
\label{supp:eq:camera_tilt_shift}
\end{equation}
Multiply the norm in \cref{supp:eq:camera_tilt_shift} by $|\varepsilon|$ to get the shift magnitude to first order. The angle is \mbox{$|\delta\theta|=|\varepsilon|\|\boldsymbol\omega\|$} in radians, so the shift is $H|\delta\theta|$. At $H=100\,\mathrm m$, a $1^\circ$ tilt corresponds to about $1.7\,\mathrm m$ of shift.

\paragraph{Relief.}
With landmarks at different heights, the same rigid tilt gives different horizontal displacements. Subtracting the horizontal displacement derivatives of landmarks $j$ and $k$ gives
\begin{equation}
 \mathbf A\boldsymbol\Omega(\mathbf P_j-\mathbf P_k)
 =(z_j-z_k)(\omega_y,-\omega_x)^\trans.
\label{supp:eq:relief_tilt_shift}
\end{equation}
A common shift cancels in \cref{supp:eq:relief_tilt_shift}. The tilt gives a first-order mismatch with the map. With uncertain matches, the horizontal corrections $\boldsymbol\delta_j$ can absorb some of the difference. The map cost $E_o$ penalizes those corrections (main-paper \cref{eq:map}). Landmarks at different heights, such as on roofs and on the ground, help distinguish tilt from a horizontal shift.

\subsection{Gravity and relative altitude}

We apply the same tilt to the camera poses to see which changes the sensors detect.

\paragraph{Gravity.}
Gravity supplies an up-direction cue $\mathbf R_i^\trans\e_3$ in camera coordinates (main-paper \cref{sec:sensors}). Along \cref{supp:eq:tiltpath}, its derivative is $-\mathbf R_i^\trans\boldsymbol\Omega\e_3$. Since $\boldsymbol\Omega\e_3=(\omega_y,-\omega_x,0)^\trans$, either horizontal tilt component changes this cue, even in hover. A turn about the vertical axis leaves the up direction unchanged. In stationary hover, a horizontal accelerometer bias can mimic the change in the gravity cue caused by a small tilt.

\needspace{8\baselineskip}
\paragraph{1. Find the relative-altitude response.}
Fix the first camera at the reference height. The predicted altitude change in main-paper \cref{eq:relative-altitude} is then \mbox{$C_{iz}-C_{1z}$}. Let \mbox{$\mathbf d_i=\mathbf C_i-\mathbf C_1$}. The common vertical shift cancels in this difference. Along \cref{supp:eq:tiltpath}, \mbox{$\mathbf d_i(\varepsilon)=\mathbf Q(\varepsilon)\mathbf d_i$}. The derivative is \mbox{$\dot{\mathbf d}_i=\boldsymbol\Omega\mathbf d_i$}, with vertical component
\begin{equation}
 \dot C_{iz}-\dot C_{1z}=\e_3^\trans\boldsymbol\Omega\mathbf d_i
 =d_{iy}\omega_x-d_{ix}\omega_y.
\label{supp:eq:altitude_tilt_derivative}
\end{equation}
The measured change is fixed, so this is also the residual derivative. Multiplying by $\varepsilon$ gives main-paper \cref{eq:altitude_tilt} for the small tilt $\varepsilon\boldsymbol\omega$.

\paragraph{2. Stack and square the responses.}
Assume independent errors with standard deviation $\sigma_a$. Divide \cref{supp:eq:altitude_tilt_derivative} by $\sigma_a$ to weight the response. Its coefficients give a row \mbox{$(d_{iy},-d_{ix})/\sigma_a$} per reading after the first. Stack the rows to form the Jacobian $\mathbf J_a$. Let \mbox{$\boldsymbol\omega_{xy}=(\omega_x,\omega_y)^\trans$}. The squared response \mbox{$\|\mathbf J_a\boldsymbol\omega_{xy}\|^2$} equals \mbox{$\boldsymbol\omega_{xy}^\trans\mathbf J_a^\trans\mathbf J_a\boldsymbol\omega_{xy}$}. To form $\mathbf J_a^\trans\mathbf J_a$, multiply each row's transpose by that row and sum.
\begin{equation}
 \mathbf H_{a,\mathrm{tilt}}=\mathbf J_a^\trans\mathbf J_a
 =\frac{1}{\sigma_a^2}\sum_{i>1}
 \begin{bmatrix}d_{iy}\\-d_{ix}\end{bmatrix}
 \begin{bmatrix}d_{iy}&-d_{ix}\end{bmatrix}.
 \label{supp:eq:altinfo}
\end{equation}
\paragraph{3. Count the detectable tilt directions.}
The rank of $\mathbf J_a$ counts independent tilt directions that affect relative altitude to first order. In hover, all rows are zero, giving rank zero. For straight flight along $x$, each row is \mbox{$(0,-d_{ix})/\sigma_a$}. The zero first entry means tilt about $x$ leaves the relative heights unchanged to first order. Tilt about $y$ tips the path up or down, giving rank one. Motion in two independent horizontal directions gives rank two and constrains both tilt angles. With a positive-definite covariance for correlated readings, a nonzero response still has positive cost. The rank therefore stays the same. For straight flight at constant speed along $x$, a steady drift in altitude readings can mimic tilt about $y$. The altitude cost in main-paper \cref{eq:relative-altitude} treats this as measurement error.

\begin{figure}[!t]
\centering\includegraphics[width=\columnwidth]{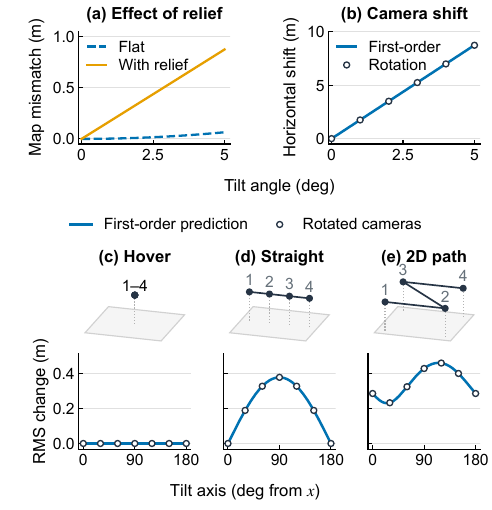}
\caption{\textbf{Tilt sensitivity in simulation.} (a,b) We vary tilt about $y$ from $0^\circ$ to $5^\circ$. (a) We compare a flat scene with one whose heights have a 10\,m standard deviation. We measure root-mean-square (RMS) map mismatch after aligning the landmarks by a single horizontal translation. (b) We measure the horizontal shift of a camera initially 100\,m above the origin. (c--e) The numbers label four camera poses along each path, initially at 100\,m. Each trial rotates the whole path by $1^\circ$ about a different horizontal axis. We measure RMS height changes relative to the first pose. In \mbox{(b--e)}, circles show the results of the full rotation and curves show the first-order predictions.}
\label{supp:fig:altitude_check}
\end{figure}

\paragraph{Numerical checks.}
\Cref{supp:fig:altitude_check}(a,b) illustrates main-paper \cref{eq:flatnull} using finite tilts. A full rigid tilt preserves the image projections, so panel (a) measures how far it shifts the map coordinates. The mismatch starts at second order on flat ground and at first order with relief, as in \cref{supp:eq:relief_tilt_shift}. Panel (b) checks the camera shift in \cref{supp:eq:camera_tilt_shift}. A separate derivative check uses 20 random seeds, three camera paths, and two map models (exact and soft XY). On flat ground, all 120 cases give zero first-order change in the image and map coordinates to numerical precision.

\Cref{supp:fig:altitude_check}(c--e) compares the first-order relative-height changes from \cref{supp:eq:altitude_tilt_derivative} with the simulated ones. In hover the curve stays at zero. For the straight flight along $x$ in \cref{supp:fig:altitude_check}(d), the curve is zero at $0^\circ$ and $180^\circ$, when the tilt axis is parallel to the flight path. It peaks at $90^\circ$, when the axis is perpendicular to the path. The 2D path responds at every axis shown. Main-paper \cref{tab:fixed_start_main} tests the sensor cues in flight, and \cref{supp:sec:results} examines how landmark height variation relates to tilt error in real flights.

%% file: supplement/tables/flights.tex
\begin{minipage}[t]{.474\textwidth}\vspace{0pt}\centering
\begin{tabular}{lrrrr@{\hspace{6pt}}rrrr}
\toprule
\rowcolor{tableHeader} & \multicolumn{4}{c}{\raisebox{-0.12em}{\includegraphics[height=.95em]{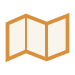}} \textit{Without a DSM}} & \multicolumn{4}{c}{\raisebox{-0.12em}{\includegraphics[height=.95em]{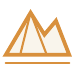}} \textit{With a DSM}} \\
\cmidrule(lr){2-5}\cmidrule(l){6-9}
Flight & XY & ATE & R@5 & $\mathrm{AUC}_{10}$ & XY & ATE & R@5 & $\mathrm{AUC}_{10}$ \\
\midrule
\multicolumn{9}{l}{\textbf{UAVScenes}} \\
\seq{AMtown01} & 1.23 & 2.03 & 99.9 & 80.8 & \cellcolor{bestcell}0.71 & \cellcolor{bestcell}1.11 & 99.9 & \cellcolor{bestcell}90.0 \\
\seq{AMtown02} & 1.25 & 1.80 & 99.5 & 83.0 & \cellcolor{bestcell}0.72 & \cellcolor{bestcell}1.09 & 99.5 & \cellcolor{bestcell}90.1 \\
\seq{AMtown03} & 1.12 & 1.78 & 99.5 & 83.4 & \cellcolor{bestcell}0.73 & \cellcolor{bestcell}1.06 & \cellcolor{bestcell}99.6 & \cellcolor{bestcell}90.3 \\
\seq{AMvalley01} & 0.79 & 1.09 & \cellcolor{bestcell}99.9 & 90.3 & \cellcolor{bestcell}0.58 & \cellcolor{bestcell}0.98 & 99.6 & \cellcolor{bestcell}91.2 \\
\seq{AMvalley02} & 0.91 & 1.96 & 97.5 & 87.7 & \cellcolor{bestcell}0.60 & \cellcolor{bestcell}1.10 & \cellcolor{bestcell}99.5 & \cellcolor{bestcell}90.4 \\
\seq{AMvalley03} & 0.95 & 1.65 & 98.8 & 86.6 & \cellcolor{bestcell}0.61 & \cellcolor{bestcell}1.24 & \cellcolor{bestcell}99.0 & \cellcolor{bestcell}89.7 \\
\seq{HKairport01} & 0.73 & 3.81 & 96.4 & 71.3 & \cellcolor{bestcell}0.48 & \cellcolor{bestcell}1.37 & \cellcolor{bestcell}99.2 & \cellcolor{bestcell}88.8 \\
\seq{HKairport02} & 0.78 & 1.98 & 94.8 & 87.0 & \cellcolor{bestcell}0.50 & \cellcolor{bestcell}1.01 & \cellcolor{bestcell}99.4 & \cellcolor{bestcell}90.6 \\
\seq{HKairport03} & 0.69 & 2.59 & 94.8 & 83.9 & \cellcolor{bestcell}0.58 & \cellcolor{bestcell}1.09 & \cellcolor{bestcell}99.0 & \cellcolor{bestcell}90.1 \\
\seq{HKairport\_GNSS01} & 2.03 & 3.03 & 96.0 & 71.3 & \cellcolor{bestcell}0.43 & \cellcolor{bestcell}1.33 & \cellcolor{bestcell}99.7 & \cellcolor{bestcell}87.1 \\
\seq{HKairport\_GNSS02} & 2.03 & 3.00 & 96.5 & 72.1 & \cellcolor{bestcell}0.42 & \cellcolor{bestcell}1.37 & \cellcolor{bestcell}99.6 & \cellcolor{bestcell}86.8 \\
\seq{HKairport\_GNSS03} & 2.07 & 3.73 & 88.0 & 68.4 & \cellcolor{bestcell}0.50 & \cellcolor{bestcell}1.40 & \cellcolor{bestcell}98.3 & \cellcolor{bestcell}87.0 \\
\seq{HKisland01} & 0.60 & 1.82 & 98.9 & 85.4 & \cellcolor{bestcell}0.35 & \cellcolor{bestcell}1.01 & \cellcolor{bestcell}99.7 & \cellcolor{bestcell}90.7 \\
\seq{HKisland02} & 0.92 & 1.96 & 97.9 & 84.6 & \cellcolor{bestcell}0.40 & \cellcolor{bestcell}1.00 & \cellcolor{bestcell}99.3 & \cellcolor{bestcell}91.0 \\
\seq{HKisland03} & 1.08 & 2.20 & 97.1 & 81.9 & \cellcolor{bestcell}0.43 & \cellcolor{bestcell}1.33 & \cellcolor{bestcell}98.6 & \cellcolor{bestcell}88.7 \\
\seq{HKisland\_GNSS01} & 0.78 & 2.31 & 99.0 & 79.0 & \cellcolor{bestcell}0.38 & \cellcolor{bestcell}1.41 & \cellcolor{bestcell}99.6 & \cellcolor{bestcell}86.6 \\
\seq{HKisland\_GNSS02} & 0.83 & 1.92 & 99.4 & 83.2 & \cellcolor{bestcell}0.46 & \cellcolor{bestcell}1.40 & \cellcolor{bestcell}99.5 & \cellcolor{bestcell}86.6 \\
\seq{HKisland\_GNSS03} & 0.75 & 2.42 & 96.7 & 79.2 & \cellcolor{bestcell}0.54 & \cellcolor{bestcell}1.65 & \cellcolor{bestcell}98.6 & \cellcolor{bestcell}85.4 \\
\rowcolor{tableHeader}\textbf{Mean} & \textbf{1.08} & \textbf{2.28} & \textbf{97.3} & \textbf{81.1} & \cellcolor{bestcell}\textbf{0.52} & \cellcolor{bestcell}\textbf{1.22} & \cellcolor{bestcell}\textbf{99.3} & \cellcolor{bestcell}\textbf{88.9} \\
\bottomrule
\end{tabular}
\end{minipage}\hfill
\begin{minipage}[t]{.514\textwidth}\vspace{0pt}\centering
\begin{tabular}{lrrrr@{\hspace{6pt}}rrrr}
\toprule
\rowcolor{tableHeader} & \multicolumn{4}{c}{\raisebox{-0.12em}{\includegraphics[height=.95em]{supplement/figures/icon-map.pdf}} \textit{Without a DSM}} & \multicolumn{4}{c}{\raisebox{-0.12em}{\includegraphics[height=.95em]{supplement/figures/icon-surface.pdf}} \textit{With a DSM}} \\
\cmidrule(lr){2-5}\cmidrule(l){6-9}
Flight & XY & ATE & R@5 & $\mathrm{AUC}_{10}$ & XY & ATE & R@5 & $\mathrm{AUC}_{10}$ \\
\midrule
\multicolumn{9}{l}{\textbf{MovingDrone}} \\
\seq{Lohmuehlenbruecke} & 2.22 & 5.97 & 79.0 & 65.0 & \cellcolor{bestcell}0.83 & \cellcolor{bestcell}1.76 & \cellcolor{bestcell}97.0 & \cellcolor{bestcell}87.7 \\
\seq{berliner\_dom4} & 0.72 & 1.84 & 96.6 & 87.2 & \cellcolor{bestcell}0.64 & \cellcolor{bestcell}1.05 & \cellcolor{bestcell}99.7 & \cellcolor{bestcell}90.5 \\
\seq{elsenstr} & 0.55 & 1.33 & 100.0 & 88.0 & \cellcolor{bestcell}0.40 & \cellcolor{bestcell}0.48 & 100.0 & \cellcolor{bestcell}95.6 \\
\seq{estrel} & 0.95 & 1.65 & 100.0 & 84.5 & \cellcolor{bestcell}0.37 & \cellcolor{bestcell}0.80 & 100.0 & \cellcolor{bestcell}94.1 \\
\seq{industrial9} & 1.17 & 1.45 & 100.0 & 86.1 & \cellcolor{bestcell}0.46 & \cellcolor{bestcell}1.13 & 100.0 & \cellcolor{bestcell}89.6 \\
\seq{kiefholzstrasse} & 1.04 & 1.54 & 100.0 & 86.4 & \cellcolor{bestcell}0.31 & \cellcolor{bestcell}0.40 & 100.0 & \cellcolor{bestcell}96.2 \\
\seq{mitte21} & 1.27 & 1.74 & \cellcolor{bestcell}100.0 & 84.0 & \cellcolor{bestcell}0.35 & \cellcolor{bestcell}0.55 & 99.9 & \cellcolor{bestcell}95.4 \\
\seqtable{schloss\_charlottenburg10} & 2.31 & 2.57 & 100.0 & 74.7 & \cellcolor{bestcell}0.32 & \cellcolor{bestcell}0.46 & 100.0 & \cellcolor{bestcell}96.2 \\
\seq{suburban9} & 2.04 & 2.27 & 100.0 & 78.1 & \cellcolor{bestcell}0.30 & \cellcolor{bestcell}0.86 & 100.0 & \cellcolor{bestcell}94.0 \\
\seq{wienerstr} & 0.81 & 1.03 & \cellcolor{bestcell}100.0 & 90.6 & \cellcolor{bestcell}0.36 & \cellcolor{bestcell}0.71 & 99.9 & \cellcolor{bestcell}95.2 \\
\rowcolor{tableHeader}\textbf{Mean} & \textbf{1.31} & \textbf{2.14} & \textbf{97.6} & \textbf{82.5} & \cellcolor{bestcell}\textbf{0.44} & \cellcolor{bestcell}\textbf{0.82} & \cellcolor{bestcell}\textbf{99.7} & \cellcolor{bestcell}\textbf{93.4} \\
\midrule
\multicolumn{9}{l}{\textbf{MultiFly}} \\
\seq{scene\_1\_30m} & \cellcolor{bestcell}1.18 & \cellcolor{bestcell}5.70 & \cellcolor{bestcell}89.4 & \cellcolor{bestcell}74.6 & 1.24 & 7.99 & 77.0 & 68.1 \\
\seq{scene\_1\_50m} & 0.76 & 1.32 & 100.0 & 88.0 & \cellcolor{bestcell}0.54 & \cellcolor{bestcell}0.88 & 100.0 & \cellcolor{bestcell}92.1 \\
\seq{scene\_2\_30m} & 0.86 & 3.18 & 92.1 & 73.9 & \cellcolor{bestcell}0.61 & \cellcolor{bestcell}2.13 & \cellcolor{bestcell}94.9 & \cellcolor{bestcell}85.2 \\
\seq{scene\_2\_50m} & 1.02 & 1.94 & \cellcolor{bestcell}100.0 & 81.1 & \cellcolor{bestcell}0.38 & \cellcolor{bestcell}0.92 & 99.5 & \cellcolor{bestcell}93.8 \\
\seq{scene\_3\_30m} & 1.25 & \cellcolor{bestcell}7.36 & \cellcolor{bestcell}97.2 & 73.4 & \cellcolor{bestcell}1.13 & 9.16 & 96.5 & \cellcolor{bestcell}78.5 \\
\seq{scene\_3\_50m} & 1.23 & \cellcolor{bestcell}2.27 & \cellcolor{bestcell}99.9 & 77.9 & \cellcolor{bestcell}0.43 & 2.41 & 93.8 & \cellcolor{bestcell}86.1 \\
\seq{scene\_4\_30m} & 0.80 & 2.29 & \cellcolor{bestcell}100.0 & 77.8 & \cellcolor{bestcell}0.74 & \cellcolor{bestcell}2.17 & 99.5 & \cellcolor{bestcell}83.5 \\
\seq{scene\_4\_50m} & 1.16 & 2.16 & 100.0 & 79.1 & \cellcolor{bestcell}0.35 & \cellcolor{bestcell}0.65 & 100.0 & \cellcolor{bestcell}95.0 \\
\rowcolor{tableHeader}\textbf{Mean} & \textbf{1.03} & \cellcolor{bestcell}\textbf{3.28} & \cellcolor{bestcell}\textbf{97.3} & \textbf{78.2} & \cellcolor{bestcell}\textbf{0.68} & \textbf{3.29} & \textbf{95.1} & \cellcolor{bestcell}\textbf{85.3} \\
\bottomrule
\end{tabular}
\end{minipage}

%% file: supplement/sections/02_implementation.tex
\section{Implementation Details}
\label{supp:sec:implementation}
For the main localization runs, we use the same geometric thresholds across all three datasets.

\paragraph{Tracking and keyframes.}
We track patches in grayscale at half the original width and height. The tracking images are \mbox{$1224\times1024$} pixels for UAVScenes, \mbox{$960\times540$} for MovingDrone, and \mbox{$1024\times768$} for MultiFly. We create a keyframe after 20 frames or as early as three frames when fewer than 200 tracked landmarks have DOP matches. We use the Features from Accelerated Segment Test (FAST) corner detector~\cite{rosten2006fast} to select at most one corner per \mbox{$50\times50$-pixel} cell without an existing landmark observation, adding up to 150 free landmarks per keyframe.

\paragraph{Map crops.}
Using the estimated keyframe pose, we project image rays onto a horizontal plane at the estimated scene height. We enclose the footprint in a heading-aligned rectangle, scale its dimensions by 1.3, and add 10\,m of padding per side. To handle viewpoint and appearance differences between UAV images and orthophotos~\cite{ortholoc}, we match the keyframe image to the crop with FlexGlue~\cite{flexglue} at \mbox{$640\times640$ pixels}.

\paragraph{Pose fitting.}
We fit a pose to identify geometrically consistent map matches. An accepted fit also supplies the pose constraint in main-paper \cref{eq:map-pose}. Random sample consensus (RANSAC)~\cite{fischler1981ransac} uses an eight-point orthographic-perspective solver to estimate horizontal position and all three rotation angles (5 DoF). We use 500 iterations. A match is an inlier if its UAV feature lies less than four pixels from the epipolar line predicted by the map point, measured at the original image resolution. Adding a map-based pose constraint requires at least 150 inliers.

We predict tilt by propagating the last SLAM orientation with bias-corrected gyroscope readings. When available, this prediction guides pose refinement through a soft tilt prior (\mbox{$\sigma=0.1^\circ$}). If the fit fails or its tilt differs from the prediction by more than $3^\circ$, we retry with the predicted tilt fixed. The three-point solver of Larsson et al.~\cite[Suppl.~Sec.~7.2]{larsson2021} then estimates XY and yaw (3 DoF). With a DSM, we use the same pose fit. The DSM heights initialize map landmarks and constrain them in BA.

\paragraph{Recovery.}
When fewer than 30 landmarks are tracked, we search a wider crop around the predicted pose to regain map constraints. The padding grows from 40\,m to at most 150\,m as time since the last tracked frame increases. A fit needs at least 60 inliers. Its horizontal position must be within the padding distance of the prediction. Its height above ground must agree with recent estimates. We add an accepted fit as a keyframe with map constraints.

\paragraph{Adaptive pose weights.}
We use the triangulated inlier heights to weight the fitted pose in main-paper \cref{eq:map-pose}. The camera height above their median is $H$. We measure landmark height spread with $r$, defined as 1.4826 times the median absolute deviation of the inlier heights plus 0.1\,cm. This offset keeps $r$ positive even when all inlier heights are equal.
By \cref{supp:eq:relief_tilt_shift}, a small tilt moves landmarks relative to one another by about $r|\delta\theta|$. A matching error of size $\sigma_{\rm match}$ can hide tilt on the scale of $\sigma_{\rm match}/r$. \Cref{supp:eq:camera_tilt_shift} turns that tilt into the horizontal shift scale $D$. \mbox{We set $\sigma_{\rm match}=1\,\mathrm{m}$.}
\begin{equation}
\begin{split}
 D&=\sigma_{\rm match}H/r,\\
 \sigma_{xy}&=\max(0.1D,0.1\,{\rm m}),\\
 \sigma_R&=\max\left(\frac{0.1D}{\max(H,1\,{\rm m})},0.05^\circ\right).
\end{split}
\label{supp:eq:adaptive}
\end{equation}
Similar landmark heights, as on flat terrain, give a small $r$ and a larger $D$. The larger scales reduce the map-pose weight once they exceed their lower bounds. We use $\sigma_R$ in radians. Without altitude input, $\sigma_{xy}$ also downweights stored heights on flatter terrain. A large horizontal correction requires a similar correction from a second keyframe.

\paragraph{Inertial simulation and weights.}
The default first-keyframe prior standard deviations are the same on all three datasets. We use 0.1\,cm for height, 10\,m/s for velocity, 0.01\,rad/s for gyroscope bias, and 0.2\,m/s$^2$ for accelerometer bias.
These priors weight the initial state, and inertial updates use recorded IMU readings on UAVScenes and MultiFly and simulated readings on MovingDrone.

We simulate 200\,Hz IMU readings for MovingDrone~\cite{orthotrack} by differentiating spline translation and interpolated reference rotations. We add white noise and random-walk bias as in OpenVINS~\cite{geneva2020openvins}, using its EuRoC noise densities and bias-walk coefficients~\cite{burri2016euroc,openvins_euroc_config}.
For a time step $\Delta t$, the standard deviation of the reading noise is the noise density divided by $\sqrt{\Delta t}$. The standard deviation of each bias increment is the walk coefficient times $\sqrt{\Delta t}$.
UAVScenes~\cite{uavscenes2025,marslvig2024} white-noise weights use the largest per-axis first-difference estimate from a five-second interval before the sequence, with assumed bias walks. MultiFly~\cite{multifly2026} uses the same EuRoC weights for its recorded IMU.
For the first pose fit on MovingDrone, we apply the tilt bias from main-paper \cref{sec:setup} about the same horizontal axis on all flights.

\paragraph{Relative-altitude inputs.}
UAVScenes uses recorded DJI-fused altitude. For MovingDrone (30\,Hz) and MultiFly (10\,Hz), we add Gaussian noise and random-walk drift to reference heights~\cite{engel2014scaleaware}. \Cref{sec:setup} of the main paper gives the noise scales. We subtract the first reading to obtain relative altitude and reuse each stream across comparisons.

For UAVScenes, we use the same altitude residual scale of 0.3\,m across all flights.

\paragraph{Initialization settings.}
For the retrieval-based starts in main-paper \cref{tab:prior_free_startup}, we follow AnyLoc~\cite{keetha2023anyloc}. We pool DINOv2 ViT-L/14 block 18 value features (448-pixel input) into a vector of locally aggregated descriptors (VLAD) using 32 map-trained clusters, then whiten it to 512 dimensions.
We index square DOP tiles with 50\,\% overlap at three to six ground scales per dataset and rotate the query in $30^\circ$ steps. RoMa v2 Turbo~\cite{roma2} and a homography fit verify up to five candidates (3-pixel threshold, at least 100 inliers and a 10\,\% minimum inlier ratio).

For a retrieval-based first-frame start, RoMa v2 Fast~\cite{roma2} rematches the selected crop. We require at least 20 inliers under the same four-pixel epipolar test. Prior-assisted and delayed starts use FlexGlue~\cite{flexglue}. Delayed starts require two keyframe alignments within 5\,m horizontally and $5^\circ$ in heading. The combined rule prefers a delayed start if at least 0.2\,s of IMU data are available in the second before the first image. For a first-frame start, this rule requires at least 150 inliers and an inlier ratio of at least 50\,\%.

%% file: supplement/sections/03_localization.tex
\section{Additional Results}
\label{supp:sec:localization}\label{supp:sec:protocol}\label{supp:sec:reporting}
We extend the localization results in main-paper \cref{sec:geopose} with baseline settings, trajectory comparisons, and per-flight scores. We also show sparse and dense reconstructions.

\subsection*{Baseline configurations}

The starting-pose prior narrows the DOP search region for COLMAP, VGGT-SLAM 2.0, VidMap, and ORB-SLAM3.

\noindent\textbf{COLMAP~\cite{schoenberger2016sfm}.} We use 1\,Hz images with fixed pinhole intrinsics. On UAVScenes and MovingDrone, we align the completed reconstruction by matching overhead renders of its MVS point cloud to the DOP with RoMa v2 Turbo~\cite{roma2}. The fit estimates scale, full rotation, and XY translation. On MultiFly, FlexGlue~\cite{flexglue} matches ten registered images to the DOP. We use the associated sparse points to fit scale, yaw, and XY translation. We use the INS tilt at the first registered frame only for the alignment. A match counts as an inlier if the aligned COLMAP point lies within 5\,m horizontally of its matched DOP location in the first fit, or within 1.5\,m during refinement. Each fit requires at least 30 inliers.

\noindent\textbf{COLMAP + Larsson~\cite{larsson2021}.} The COLMAP alignment guides DOP cropping. The solver pairs COLMAP camera rays with their matched DOP coordinates to estimate scale, rotation, and horizontal translation.

\noindent\textbf{COLMAP + GCP.} DSM heights turn the COLMAP map matches into 3D point pairs. We fit scale, rotation, and translation using at least 30 point pairs within 1.5\,m of each other in 3D after alignment.

\noindent\textbf{Kume et al.~\cite{kume2015}.} We start with a COLMAP reconstruction and use simulated noisy camera positions to place it approximately in the map frame. Gravity warps the camera images toward the DOP viewpoint on all three datasets. For SIFT~\cite{lowe2004sift}, we crop the map around the noisy camera positions. For FlexGlue~\cite{flexglue}, the crop covers the COLMAP landmarks visible in each image. BA refines the poses and landmarks using image observations and DOP matches.

\noindent\textbf{VGGT-SLAM 2.0~\cite{maggio2026vggtslam2}.} We use 1\,Hz images and a 16-frame submap step. AGL sets the initial scale. RoMa v2 Turbo~\cite{roma2} matches an overhead render to the DOP. The matches link 3D points to map XY to estimate scale, rotation, and horizontal translation. We refine the alignment using matches from smaller map crops. A reference camera height sets the vertical offset.

\noindent\textbf{VidMap~\cite{pataki2026vidmap}.} We match video keyframes to the DOP, linking reconstructed 3D points to map XY. The final fit estimates scale, yaw, and XY translation, fixing tilt to the reference value at the first keyframe.

\noindent\textbf{ORB-SLAM3~\cite{orbslam3}.} Video and IMU provide metric odometry. We match the first tracked frame to the DOP to estimate a map pose. This pose sets the rotation and translation for the entire trajectory, preserving its metric scale.

\noindent\textbf{Mao et al.~\cite{mao2022}.} VINS-Mono~\cite{vins} estimates a local trajectory from video and IMU with loop closure disabled. Heading sets initial yaw and rotates images for SIFT~\cite{lowe2004sift} matching across the DOP. We use flight-controller yaw on UAVScenes, INS heading on MultiFly, and simulated heading on MovingDrone ($5^\circ$ constant-bias and $1^\circ$ reading standard deviations). The map matches give a horizontal shift for the VIO points. PnP estimates a camera position from the shifted points and their image observations. The pose graph uses standard deviations of 1\,m for these positions, 0.5\,m for relative VIO translation, and $1^\circ$ for relative VIO rotation.

\noindent\textbf{OrthoTrack~\cite{orthotrack}.} OrthoTrack uses Base for coarse matching and Precise for fine matching. It starts with global search by default. It adds DSM heights to DOP matches at keyframes and tracks the same points between keyframes. PnP estimates camera poses from the resulting 3D points and their image observations.

\noindent\textbf{DROID-SLAM~\cite{droidslam} and DPVO~\cite{dpvo}.} Both methods estimate local trajectories from video. Following the DROID-SLAM comparison in OrthoTrack~\cite{orthotrack}, we align each segment between consecutive keyframes with map poses from RoMa v2 Turbo and a DSM. The first map pose sets the segment's position and orientation. We scale the segment to match the distance between the two map poses.

For baselines that need a height offset for scoring, we use one reference camera elevation to set a constant offset for the full trajectory.

\paragraph{Georeferenced localization comparison.}
In \cref{supp:fig:trajectories}, DSM-free OrthoSLAM estimates georeferenced poses online (\mbox{0.91--1.17\,m} XY across all six flights). COLMAP, aligned after reconstruction, has slightly lower errors on \seq{HKisland02} and \seq{scene\_4\_50m}. It drifts on \seq{scene\_2\_50m} (58\,m higher XY). Adding a DSM lowers XY by \mbox{0.31--0.81\,m} and also lowers ATE on all six flights.

\paragraph{Effect of a DSM on individual flights.}
\Cref{supp:tab:flights} compares causal localization with and without DSM heights on the same 36 flights. Adding a DSM lowers horizontal error on 35 flights (0.06\,m higher on MultiFly \seq{scene\_1\_30m}).

%% file: supplement/sections/04_reconstruction.tex
\paragraph{Sparse and dense reconstruction.}
\Cref{sec:reconstruction_evaluation} of the main paper reports the reconstruction averages.
We run COLMAP MVS~\cite{schoenberger2016mvs} with the same images and settings, using fixed camera poses from OrthoSLAM or COLMAP.
\Cref{supp:fig:reconstruction3d_pairs} shows sparse landmarks alongside MVS surfaces, and \cref{supp:fig:reconstruction3d} shows six more sparse maps with trajectories.

\begin{table}[!tb]
\centering\fontsize{7}{8.6}\selectfont\setlength{\tabcolsep}{1.35pt}
\caption{\textbf{Continuing map constraints.} The full system uses both map constraints. Its row gives absolute scores. Other rows show changes (SR and R@5 in percentage points, XY in meters). {\setlength{\fboxsep}{1pt}\colorbox{worsecell}{Red} and \colorbox{bettercell}{green}} mark worse and better results. Darker shades indicate larger changes within a column.}
\label{supp:tab:mapconstraints}
\input{supplement/tables/map_constraints}
\end{table}

\begin{figure*}[tb]
\centering\includegraphics[trim=0bp 11bp 0bp 5bp,clip,width=\textwidth]{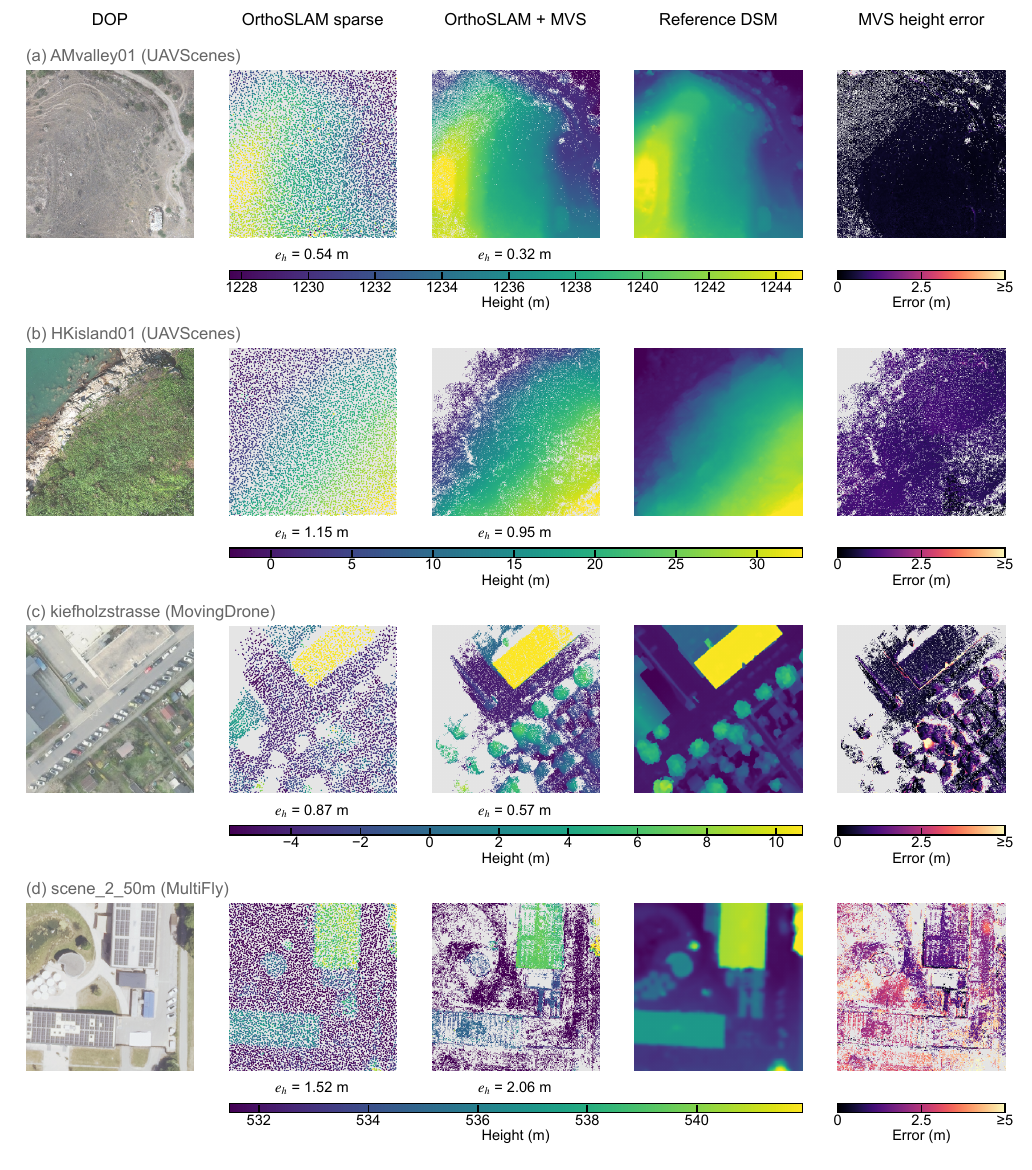}
\caption{\textbf{Sparse and dense geometry.} Each row shows an 80\,m square from one flight. Height errors $e_h$ are measured within each square. The final column compares MVS heights with the reference DSM.}
\label{supp:fig:reconstruction}
\end{figure*}

\Cref{supp:fig:reconstruction} shows that MVS recovers more continuous surfaces and lowers median height error in three of four examples (by 0.20--0.30\,m). The MultiFly example gains coverage, with a 0.54\,m increase in median height error.

%% file: supplement/tables/map_constraints.tex
\begin{tabular}{@{}lrrr@{\hspace{3pt}}rrr@{\hspace{3pt}}rrr}
\toprule
 & \multicolumn{3}{c}{UAVScenes} & \multicolumn{3}{c}{MovingDrone} & \multicolumn{3}{c}{MultiFly} \\
\cmidrule(lr){2-4}\cmidrule(lr){5-7}\cmidrule(l){8-10}
Constraints & SR$\uparrow$ & XY$\downarrow$ & R@5$\uparrow$ & SR$\uparrow$ & XY$\downarrow$ & R@5$\uparrow$ & SR$\uparrow$ & XY$\downarrow$ & R@5$\uparrow$ \\
\midrule
\textbf{Full system} & \textbf{100.0} & \textbf{1.08} & \textbf{97.3} & \textbf{100.0} & \textbf{1.31} & \textbf{97.6} & \textbf{100.0} & \textbf{1.03} & \textbf{97.3} \\
Pose only & \cellcolor{worsecell!21!white}-5.6 & \cellcolor{worsecell!15!white}+0.60 & \cellcolor{worsecell!31!white}-17.4 & \cellcolor{worsecell!78!white}-60.0 & \cellcolor{worsecell!39!white}+24.53 & \cellcolor{worsecell!92!white}-86.9 & \cellcolor{worsecell!34!white}-12.5 & \cellcolor{worsecell!25!white}+3.93 & \cellcolor{worsecell!57!white}-47.6 \\
Landmarks only & 0.0 & \cellcolor{worsecell!12!white}+0.09 & \cellcolor{worsecell!13!white}-1.2 & 0.0 & \cellcolor{bettercell!12!white}-0.27 & \cellcolor{worsecell!13!white}-0.6 & 0.0 & \cellcolor{bettercell!12!white}-0.06 & \cellcolor{worsecell!13!white}-1.0 \\
Map at start only & \cellcolor{worsecell!100!white}-55.6 & \cellcolor{worsecell!100!white}+19.06 & \cellcolor{worsecell!100!white}-82.4 & \cellcolor{worsecell!100!white}-80.0 & \cellcolor{worsecell!100!white}+79.75 & \cellcolor{worsecell!100!white}-96.0 & \cellcolor{worsecell!100!white}-50.0 & \cellcolor{worsecell!100!white}+26.19 & \cellcolor{worsecell!100!white}-93.7 \\
\bottomrule
\end{tabular}

%% file: supplement/sections/05_ablations.tex
\section{Further Ablations}
\label{supp:sec:results}
We test map constraints, DSM errors, and attitude errors, then relate tilt error to landmark height variation.

\paragraph{Continuing map constraints.}
\Cref{supp:tab:mapconstraints} tests which map constraints are needed after a common initialization. All variants use FlexGlue and share the same sensors and flights. \emph{Landmarks only} keeps the landmark XY constraints $E_o$ in main-paper \cref{eq:map} and still fits keyframe poses to verify matches. It omits the map-based pose term $E_{\rm pose}$ in main-paper \cref{eq:map-pose}. All flights still succeed, and the largest drop in R@5 is 1.2 percentage points on UAVScenes.

\emph{Map at start only} uses orthophoto matches to estimate the initial pose and landmarks. It adds no new map matches during the flight and fails on at least half the flights in each dataset. \emph{Pose only} uses later map matches to constrain keyframe poses through $E_{\rm pose}$ and drops the landmark XY term. This improves recall over using the map only at startup. R@5 still drops by 17.4--86.9 points from the full system. Continuing landmark constraints retain most of the benefit of map matching.

\paragraph{DSM sensitivity.}
\label{supp:sec:sensitivity}
\Cref{supp:tab:sensitivity} tests OrthoSLAM on \seq{AMtown03} and \seq{AMvalley03} from UAVScenes and \seq{schloss\_charlottenburg10} and \seq{suburban9} from MovingDrone. For each perturbation, OrthoSLAM uses the modified DSM at initialization and at every later map update. We keep the orthophoto and evaluation reference fixed. For the patch tests, we divide the map into 50\,m squares and raise or lower the DSM by 15\,m in about one quarter of them.

\begin{table}[tb]
\centering\fontsize{7.5}{9.1}\selectfont\setlength{\tabcolsep}{2pt}
\caption{\textbf{OrthoSLAM with DSM errors.} Each perturbation applies throughout the flight. The clean DSM row gives absolute values. Other rows show changes in XY (meters) and R@5 (percentage points). SR counts successes out of four. Shading follows \cref{supp:tab:mapconstraints}.}
\label{supp:tab:sensitivity}
\input{supplement/tables/sensitivity}
\end{table}

A clean DSM reduces XY from 1.61\,m without a DSM to 0.49\,m. A 5\,m lateral shift has a modest effect (0.16\,m higher XY). Raising patches reduces R@5 by 6.1 points. Lowering them reduces it by 24.4 points, mainly because of large position errors on one flight. R@5 includes all four flights. The patch offsets increase mean XY by at most 0.19\,m among successful flights. Correlated noise gives nearby locations similar height errors and has the largest effect (1.07\,m higher XY and 30.6 points lower R@5). In these tests, errors in local heights matter more than shifting the entire DSM.

\paragraph{Attitude sensitivity.}
\Cref{supp:tab:attitude_sensitivity} tests the same four flights without a DSM. One test rotates the startup gravity cue. The other simulates a fixed IMU-to-camera misalignment by applying the same rotation about the camera's $x$ axis to each gyroscope and accelerometer vector after startup. Both tests share the same starting map pose and landmarks.

\begin{table}[tb]
\centering\fontsize{7.5}{9.1}\selectfont\setlength{\tabcolsep}{2pt}
\caption{\textbf{OrthoSLAM with attitude errors.} Changes use the DSM-free reference. Units and shading follow \cref{supp:tab:sensitivity}.}
\label{supp:tab:attitude_sensitivity}
\input{supplement/tables/attitude_sensitivity}
\end{table}

Rotating the gravity cue at startup lowers R@5 by at most 0.4 points. A persistent $3^\circ$ IMU misalignment has a larger effect (8.5--10.3 points lower R@5), even though all four flights still succeed.

\begin{figure}[tb]
\centering\includegraphics[trim=0bp 13bp 0bp 3bp,clip,width=\columnwidth]{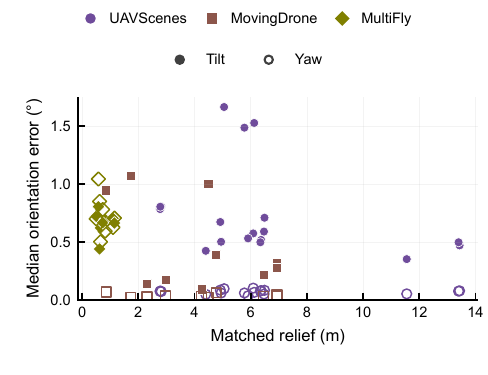}
\caption{\textbf{Orientation error and landmark height variation.} Each marker represents one full flight using causal poses.}
\label{supp:fig:orientation}
\end{figure}

\paragraph{Orientation error and landmark height variation.}
\label{supp:sec:orientation}
In \cref{supp:fig:altitude_check}(a), the same tilt causes more disagreement with the orthophoto when landmarks vary in height, making tilt easier to detect. To see whether this pattern also appears in real flights, \cref{supp:fig:orientation} plots each flight's median tilt and yaw errors against the median height spread of landmarks matched to the orthophoto (\emph{matched relief}).
\input{supplement/sections/05_orientation_interpretation}

%% file: supplement/tables/sensitivity.tex
\begin{tabular}{@{}lrrr}
\toprule
Condition & SR & XY (m) & R@5 \\
\midrule
\textbf{With a clean DSM} & \textbf{4/4} & \textbf{0.49} & \textbf{99.7} \\
5 m lateral shift & 4/4 & \cellcolor{worsecell!28!white}+0.16 & \cellcolor{worsecell!21!white}-2.2 \\
Correlated noise (nominal $\sigma=3$\,m) & \cellcolor{worsecell!100!white}3/4 & \cellcolor{worsecell!100!white}+1.07 & \cellcolor{worsecell!100!white}-30.6 \\
Raised patches ($+15$\,m) & 4/4 & \cellcolor{worsecell!30!white}+0.19 & \cellcolor{worsecell!32!white}-6.1 \\
Lowered patches ($-15$\,m) & \cellcolor{worsecell!100!white}3/4 & \cellcolor{worsecell!26!white}+0.14 & \cellcolor{worsecell!83!white}-24.4 \\
\bottomrule
\end{tabular}

%% file: supplement/tables/attitude_sensitivity.tex
\begin{tabular}{@{}lrrr}
\toprule
Condition & SR & XY (m) & R@5 \\
\midrule
\textbf{Without a DSM} & \textbf{4/4} & \textbf{1.61} & \textbf{99.6} \\
\multicolumn{4}{l}{\textit{Initial gravity cue}} \\
$-3^\circ$ & 4/4 & \cellcolor{bettercell!15!white}-0.01 & \cellcolor{worsecell!15!white}-0.2 \\
$-1^\circ$ & 4/4 & \cellcolor{worsecell!90!white}+0.15 & \cellcolor{worsecell!15!white}-0.4 \\
$+1^\circ$ & 4/4 & \cellcolor{worsecell!100!white}+0.17 & \cellcolor{worsecell!15!white}-0.1 \\
$+3^\circ$ & 4/4 & \cellcolor{worsecell!65!white}+0.10 & \cellcolor{bettercell!15!white}+0.1 \\
\addlinespace[2pt]
\multicolumn{4}{l}{\textit{IMU readings rotated after startup}} \\
$-3^\circ$ & 4/4 & \cellcolor{worsecell!48!white}+0.28 & \cellcolor{worsecell!85!white}-8.5 \\
$-1^\circ$ & 4/4 & \cellcolor{worsecell!15!white}+0.04 & \cellcolor{worsecell!15!white}-0.5 \\
$+1^\circ$ & 4/4 & \cellcolor{bettercell!15!white}-0.01 & \cellcolor{worsecell!15!white}-0.5 \\
$+3^\circ$ & 4/4 & \cellcolor{worsecell!100!white}+0.73 & \cellcolor{worsecell!100!white}-10.3 \\
\bottomrule
\end{tabular}

%% file: supplement/sections/05_orientation_interpretation.tex
The UAVScenes flights on the right of the plot have the most landmark height variation and low tilt errors, consistent with the simulation.

%% file: supplement/sections/06_map_initialization.tex
\section{Orthophoto Date}
\label{supp:sec:mapchanges}

\begin{figure*}[!tp]
\centering\includegraphics[width=.972\textwidth]{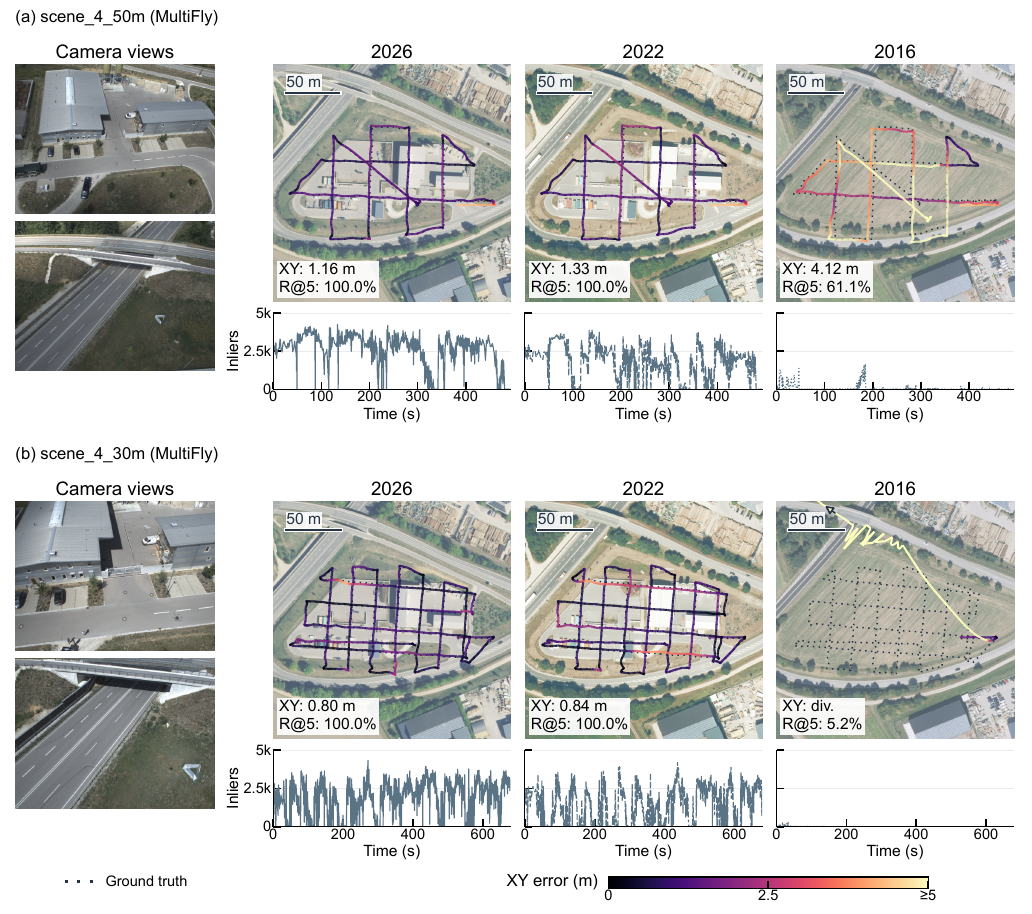}
\caption{\textbf{Effect of orthophoto date on localization.} The 2016 DOP shows an open field where the UAV views and newer DOPs show buildings. Scores cover full flights.}
\label{supp:fig:mapdates}
\end{figure*}

\begin{figure*}[!tp]
\centering\includegraphics[width=\textwidth]{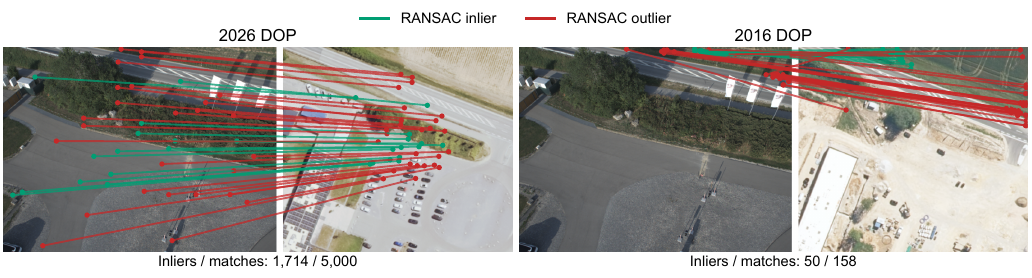}
\caption{\textbf{Image-to-orthophoto matches across map dates.} Both panels show UAV frame 50 of \seq{scene\_2\_30m} (left) and the same map area at each date (right). The 2016 DOP shows pale construction ground at the site of the gray parking lot and a greener field across the road. Each panel draws up to 40 matches. The counts cover all tested matches, using the four-pixel epipolar test in \cref{supp:sec:implementation}.}
\label{supp:fig:matches}
\end{figure*}

Image-to-orthophoto matches anchor the trajectory, and tracking carries these constraints across frames. Matching depends on overlap, viewpoint, map resolution, and changes in the scene~\cite{ortholoc}.

\Cref{supp:fig:mapdates} compares the 2026, 2022, and 2016 DOPs on two flights from main-paper \cref{tab:map_quality_main}.\footnote{Bayerische Vermessungsverwaltung, CC BY 4.0: \url{https://geodatenonline.bayern.de/geodatenonline/seiten/wms_dop_hist}.} The runs share initialization and vary the DOP for later map queries. Both flights retain full recall with the newer maps. With the 2016 DOP, buildings are missing and inlier counts drop to near zero. Only the 50\,m flight succeeds, possibly because its wider view retains more unchanged features.
\Cref{supp:fig:matches} shows how scene changes affect matching in a single frame. The construction site in the 2016 DOP shares few features with the parking lot in the UAV image. The 2016 inliers cluster near the road.

%% file: supplement/sections/07_runtime.tex
\section{Runtime}
\label{supp:sec:runtime}
The full-flight speed comparison uses an NVIDIA A40 with four CPU cores.

\begin{table}[tb]
\centering\footnotesize\setlength{\tabcolsep}{3pt}
\caption{\textbf{Synchronous and asynchronous throughput.} Means after initialization on an NVIDIA A40, using the same DSM-free flights in both modes. The UAVScenes subset includes all 12 flight pairs completed by the timing cutoff. Async input is the rate at which loaded frames reach the queue, including frames dropped when it fills. Throughput includes finishing queued frames and pending updates. Sync drops no frames. Blue marks faster output.}
\label{supp:tab:runtime_modes}
\input{supplement/tables/runtime_modes}
\end{table}

\begin{table}[tb]
\centering\footnotesize\setlength{\tabcolsep}{4pt}\renewcommand{\arraystretch}{1.0}
\caption{\textbf{Component times (ms).} Mean per-operation times across DSM-free flights in main-paper \cref{tab:pose_dsm_free}.}
\label{supp:tab:runtime_components}
\input{supplement/tables/components}
\end{table}

\begin{table}[!t]
\centering\footnotesize\setlength{\tabcolsep}{3pt}
\caption{\textbf{Resource sensitivity.} Median end-to-end FPS on an NVIDIA A40 over three runs of MovingDrone \seq{estrel} per setting. MPS gives the requested GPU compute limit. Blue shades rank methods by row.}
\label{supp:tab:resources}
\input{supplement/tables/resources}
\end{table}

\begin{figure}[!t]
\centering\includegraphics[width=\columnwidth]{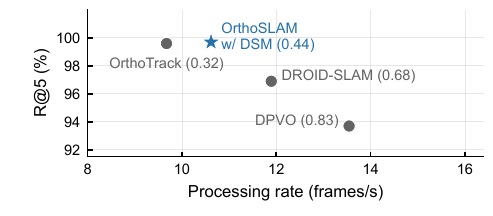}
\caption{\textbf{Processing speed and pose recall on MovingDrone.} R@5 and XY (m, in parentheses) are from main-paper \cref{tab:pose_dsm_free} (causal OrthoSLAM). Timing covers all 10 flights, including initialization. DROID-SLAM and DPVO times include odometry, map matching and pose fitting at preselected keyframes, and segment alignment.}
\label{supp:fig:runtime_tradeoff}
\end{figure}

\begin{figure}[t]
\centering
\includegraphics[trim=0bp 12bp 0bp 2bp,clip,width=\columnwidth]{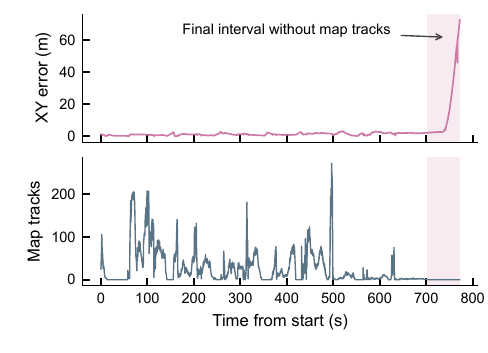}
\par\smallskip
\includegraphics[trim=0bp 8bp 0bp 9bp,clip,width=\columnwidth]{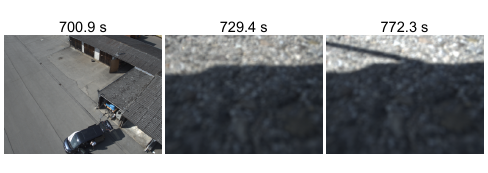}
\caption{\textbf{Loss of map tracks during landing.} For MultiFly \seq{scene\_3\_30m}, the thumbnails show the first, middle, and last frames of the shaded interval.}
\label{supp:fig:landing}
\end{figure}

\paragraph{Method comparison.}
In \cref{supp:fig:runtime_tradeoff}, OrthoSLAM with a DSM achieves recall on par with OrthoTrack and runs faster (10.6 vs.\ 9.7 frames/s).

\paragraph{Asynchronous processing.}
Synchronous tracking waits for map matching and window updates (\cref{supp:tab:runtime_components}). \mbox{Asynchronous mode} runs both in the background while tracking takes frames from a ten-frame queue. It drops new frames when the queue fills. On MovingDrone, throughput rises from \mbox{13.3 to 27.3 poses/s}, close to the 30 frames/s input rate, with 5.8\,\% of input frames dropped (\cref{supp:tab:runtime_modes}).

\paragraph{Reduced compute.}
To approximate a smaller onboard compute budget, we reduce CPU cores or cap GPU compute on the A40 via NVIDIA Multi-Process Service (MPS). On the MovingDrone flight in \cref{supp:tab:resources}, both synchronous OrthoSLAM variants achieve a median of at least 6.0 frames/s under all tested limits.

%% file: supplement/tables/runtime_modes.tex
\begin{tabular}{@{}lrrrrr@{}}
\toprule
 & \multicolumn{2}{c}{Input (frames/s)} & \multicolumn{2}{c}{Throughput (poses/s)} & Async \\
\cmidrule(lr){2-3}\cmidrule(lr){4-5}\cmidrule(l){6-6}
Dataset (flights) & Camera & Async & Sync & Async & Drop (\%) \\
\midrule
UAVScenes (12)   & 10 &  8.3 &  5.7 & \cellcolor{bestcell}\textbf{8.0}  & 2.7 \\
MovingDrone (10) & 30 & 30.0 & 13.3 & \cellcolor{bestcell}\textbf{27.3} & 5.8 \\
MultiFly (8)     & 10 &  6.6 &  3.8 & \cellcolor{bestcell}\textbf{6.5}  & 0.2 \\
\bottomrule
\end{tabular}

%% file: supplement/tables/components.tex
\begin{tabular}{@{}lrrr@{}}
\toprule
Dataset & Match & Track & Window \\
\midrule
UAVScenes & 269.1 & 14.9 & 247.8 \\
MovingDrone & 287.0 & 4.6 & 124.2 \\
MultiFly & 250.5 & 8.2 & 81.3 \\
\bottomrule
\end{tabular}

%% file: supplement/tables/resources.tex
\begin{tabular}{@{}lrrr@{}}
\toprule
Cores / MPS & OrthoTrack & \shortstack{OrthoSLAM\\(w/o DSM)} & \shortstack{OrthoSLAM\\(w/ DSM)} \\
\midrule
4 / 100\% & \cellcolor{thirdcell}9.0 & \cellcolor{secondcell}11.3 & \cellcolor{bestcell}\textbf{11.7} \\
4 / 25\% & \cellcolor{thirdcell}5.8 & \cellcolor{secondcell}10.1 & \cellcolor{bestcell}\textbf{10.6} \\
4 / 10\% & \cellcolor{thirdcell}4.7 & \cellcolor{bestcell}\textbf{6.5} & \cellcolor{secondcell}6.3 \\
2 / 100\% & \cellcolor{bestcell}\textbf{7.8} & \cellcolor{secondcell}6.1 & \cellcolor{thirdcell}6.0 \\
\bottomrule
\end{tabular}

%% file: supplement/sections/08_failures.tex
\needspace{4\baselineskip}
\section{Drift During Landing}
\label{supp:sec:failures}
\Cref{supp:fig:landing} shows how the trajectory drifts when map tracks are lost during landing.

The IMU, relative-altitude input, and remaining local feature tracks still support pose estimates. XY error reaches about 73\,m near landing, with a median of 1.25\,m across the flight. Full-flight localization scores include difficult intervals such as the landing shown here.